\pdfoutput=1
\documentclass[11pt]{article}
\usepackage[preprint]{acl}
\usepackage{times}
\usepackage{latexsym}
\usepackage[T1]{fontenc}
\usepackage[utf8]{inputenc}
\usepackage{microtype}
\usepackage{inconsolata}
\usepackage{graphicx}
\usepackage{amsmath}
\usepackage{amssymb}
\usepackage{booktabs}
\usepackage{tabularx}
\usepackage{placeins}
\usepackage{xcolor}
\usepackage{xurl}
\usepackage{colortbl}
\definecolor{harm}{HTML}{D8473A}
\usepackage[most]{tcolorbox}
\usepackage{upquote}
\usepackage{soul}
\definecolor{boxink}{HTML}{252B32}
\definecolor{misread}{HTML}{B5523B}
\definecolor{slotfill}{HTML}{E6EDF5}\definecolor{slotdraw}{HTML}{7F96AE}
\newtcolorbox{promptbox}[2][]{enhanced, colback=white, colframe=boxink!38, boxrule=0.4pt, arc=1.2pt,
  left=4pt, right=4pt, top=3pt, bottom=3pt, boxsep=0pt, toptitle=1.6pt, bottomtitle=1.6pt,
  colbacktitle=boxink!6, coltitle=boxink, titlerule=0.3pt, fonttitle=\sffamily\bfseries\fontsize{8}{9.6}\selectfont,
  title={#2}, fontupper=\ttfamily\fontsize{7.6}{9.4}\selectfont, fontlower=\sffamily\fontsize{7.6}{9.4}\selectfont,
  before upper={\raggedright\setlength{\parskip}{0.8pt}\setlength{\parindent}{0pt}},
  before lower={\raggedright\setlength{\parindent}{0pt}}, #1}
\newcommand{\pl}[1]{\par\hangindent=1.2em\hangafter=1\noindent#1}
\newcommand{\blankline}{\par\vspace{5pt}}
\newcommand{\slot}[1]{{\setlength{\fboxsep}{1pt}\setlength{\fboxrule}{0.4pt}%
  \fcolorbox{slotdraw}{slotfill}{\normalfont\sffamily\fontsize{7.4}{8.4}\selectfont\itshape\color{boxink}\strut #1}}}
\newcommand{\opt}[1]{{\normalfont\sffamily\color{boxink!55}[}#1{\normalfont\sffamily\color{boxink!55}]}}
\newcommand{\role}[1]{{\normalfont\sffamily\bfseries\fontsize{7.4}{8.4}\selectfont\color{boxink!62}#1}}
\newcommand{\gloss}[1]{{\normalfont\sffamily\fontsize{7.4}{8.4}\selectfont\color{boxink!62}#1}}
\newcommand{\omitted}[1]{{\normalfont\sffamily\itshape\fontsize{7.4}{8.4}\selectfont\color{boxink!62}[\dots\ #1\dots]}}
\makeatletter
\DeclareRobustCommand{\cond}[1]{\leavevmode{\fontsize{\fpeval{0.9*\f@size}}{\f@baselineskip}\selectfont\sffamily #1}}
\makeatother
\newcommand{\xref}[2]{\hyperref[#2]{#1~\ref*{#2}}}
\newcommand{\sref}[1]{\hyperref[#1]{\S\ref*{#1}}}
\title{Showing the Reasoning Hinders Correction:\\
What a Language Model Should See When It Retries}
\author{Yiderigun Borjigin\textsuperscript{1} \quad Christian J. Cyron\textsuperscript{2,3} \quad Roland Aydin\textsuperscript{1,4} \\
  \textsuperscript{1}Saarland University \quad \textsuperscript{2}Hamburg University of Technology \quad \textsuperscript{3}Helmholtz-Zentrum Hereon \\
  \textsuperscript{4}German Research Center for Artificial Intelligence (DFKI)}
\begin{document}
\maketitle

\begin{abstract}
Language models are often asked to try again after a verifier judges their first attempt incorrect.
A reasoning model's attempt has two parts: the reasoning and the final response that gives the answer.
Should the retry see the reasoning?
It could help the retry find the mistake, or pull it back to the wrong answer.
We vary only what the retry prompt shows, using open-weight models on math, multiple-choice and
logic problems.
Reasoning models fix 27\% of wrong attempts when shown the final response and a note that the attempt was judged
incorrect.
Adding the reasoning lowers this share to 8\%.
Reasoning for another problem lowers it as much, while unrelated text of the same
length lowers it less.
The reasoning also hinders correction across up to three retries and, for three of five models, when kept in the chat
history. It does help when a correct attempt is wrongly judged incorrect: retries keep the correct answer 90\% of the time,
against 82\% with the final response and 65\% with only the answer. With the real verifiers we test, most rejections are
right, so lost fixes outweigh this gain.
Retry prompts built from the attempt should not show the reasoning.
\end{abstract}

\section{Introduction}
\label{sec:intro}

Large language models (LLMs) are often asked to solve a problem again after a verifier,
such as a unit test, a reference answer or a judge model, has rejected their answer, that is, judged it
incorrect. Self-refinement loops feed an LLM its own earlier output
\citep{madaan2023selfrefine,shinn2023reflexion}, and coding agents re-run a step after a test
fails. Multi-turn training rewards a second try \citep{kumar2025score}, including after
the first is judged incorrect \citep{liu2025tryagain}. We call the model's first try the
\emph{attempt} and its next try the \emph{retry}. Each of these systems must decide which
parts of the attempt the retry sees. A reasoning model's attempt has two parts: the reasoning
text and the final response that follows it. Model providers handle the reasoning text
differently: some chat templates drop the reasoning of earlier turns, while others
keep it.\footnote{By default the Qwen3.5, Gemma-4 and
gpt-oss templates drop earlier turns' reasoning, while recent Claude models keep
passed-back reasoning from all turns, and the providers of GLM-4.7 and MiniMax-M2 recommend keeping it for agents (\xref{Appendix Table}{tab:providers}).}

\begin{figure*}[t]
\centering
\includegraphics[width=\textwidth]{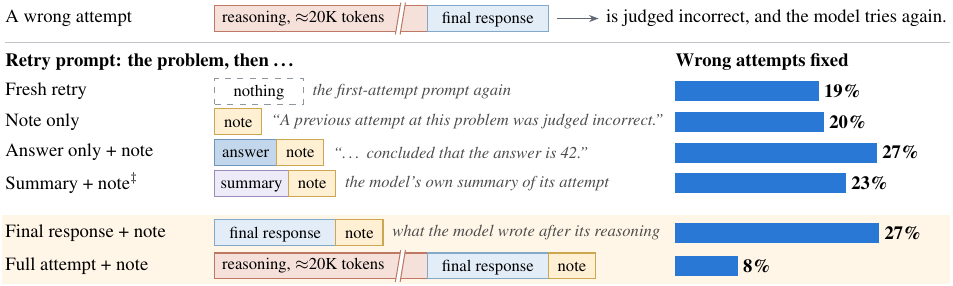}
\caption{\textbf{Adding the reasoning to the retry prompt lowers the share of wrong attempts fixed from 27\% to 8\%.}
The two shaded rows differ only in the reasoning text. Four reasoning models, pooled. $^\ddagger$Run after the other
results were known.}
\label{fig:conditions}
\end{figure*}

Should the retry see that reasoning? The reasoning records what the model tried, so the
retry could use it to find the mistake. But it is also a plausible argument for the wrong answer, so it
could pull the retry back to that answer. We say the reasoning hinders correction when
fewer wrong attempts are corrected with it than without it. \citet{cheng2026contextualdrag} show that earlier
attempts left in the context pull later attempts toward the same errors, but their attempts are final
responses with the reasoning removed, so they cannot tell what the reasoning adds. One small
single-model ablation points to the reasoning as the part that pulls \citep{cao2026metacognitive}.

We ask three questions.
(1)~Does seeing the reasoning help the retry fix the mistake, or pull it back to the wrong answer?
(2)~If the reasoning hinders correction, is that because of what it says about this problem, or would
other reasoning, or any text of the same length, do the same? (3)~When a correct attempt is wrongly judged
incorrect, which parts of the attempt help the retry keep the correct answer?

To answer these questions, we compare retries of the same attempt, varying only what the retry
sees: nothing (a fresh retry), the answer only, the final response, or the
full attempt, reasoning included. We test each condition with and without
a note that the attempt was judged incorrect. The note is true for wrong attempts and false for correct
ones, as when a verifier rejects a correct answer. For the second question, we also replace the reasoning
with another problem's reasoning or with unrelated text of the same length. As in self-refinement loops,
the main design pastes the attempt into the retry prompt (\xref{Figure}{fig:conditions}); a second design
keeps it in the chat history.

We study seven settings, each one model with thinking on or off, from four open-weight
families, on 997 problems: competition math, multiple-choice questions and logic
puzzles.\footnote{Code and data:
\href{https://github.com/Ydrg9989/retry-prompt}{\nolinkurl{github.com/Ydrg9989/retry-prompt}}} We check the main result on larger versions of two of these models, Qwen3.5-27B and gpt-oss-120b. A retry fixes a
wrong attempt when it gives the correct answer, and keeps a correct attempt when it gives the
correct answer again. Our results show that:

\begin{enumerate}
    \item \textbf{Showing the reasoning hinders correction.} With the note, reasoning models
    fix 27\% of wrong attempts when the retry prompt shows the final response, but 8\% when
    it also shows the reasoning. Most retries shown the reasoning repeat the wrong answer.
    When the attempt stays in the chat history, the reasoning detectably lowers fixes in three of the five models we tested (\xref{Section}{sec:layer-results}).
    \item \textbf{Reasoning text hinders correction even when written for another problem,}
    while unrelated text of the same length hinders it less (\xref{Section}{sec:checks}).
    \item \textbf{A false note does the most damage when the retry sees only the answer:}
    retries shown the final response or the reasoning mostly keep the correct answer, but
    in the Gemma-4 and Qwen3.5 settings those shown only the answer often lose it, by moving to another answer or running out of
    output tokens (\xref{Section}{sec:feedback-results}).
    \item \textbf{A retry prompt built from the attempt should not show the reasoning,} as long as at least three in four of the
    verifier's rejections are right. The reasoning costs 12 to 28 points of accuracy in three separate checks: with real verifiers,
    across up to three retries and, on puzzles, with feedback that names the violated clues. The final response with the note, or a fresh retry, leaves more
    retries correct; with real verifiers these two do not detectably differ (\xref{Section}{sec:policy}).
\end{enumerate}

\section{Related Work}
\label{sec:related}

\paragraph{Self-correction.} Self-refinement loops give a model its own
earlier output to improve on \citep{madaan2023selfrefine,shinn2023reflexion}. Without
reliable feedback, such revision rarely helps \citep{kamoi2024when} and often lowers
accuracy \citep{huang2024cannot}, and even nearly perfect external feedback is taken up
only in part \citep{jiang2025feedback}. Revision also moves answers both ways, so its
effect splits into fixing wrong answers and keeping correct ones
\citep{kumar2025score,yang2025confidence}.
These studies vary the prompt, the feedback or the training. We vary which parts of the
attempt the retry sees.

\paragraph{Errors in context.} Failed attempts left in the context, shown as final responses
without their reasoning, pull later generations toward similar errors, even when labelled
incorrect \citep{cheng2026contextualdrag}. Repairing failed code is often little better than
resampling \citep{olausson2024selfrepair}, and models that take a wrong turn in a
conversation seldom recover \citep{laban2026lost}. None of these studies varies which part of
the earlier attempt the next one sees, so it remains open which part does the pulling; one small
single-model ablation, with overlapping intervals, points to the reasoning
\citep[Table~2]{cao2026metacognitive}. Reasoning can also help: after an oracle rejects an attempt written as discrete steps, a model can locate the attempt's first wrong step, and correction improves when the model starts again from the step before it \citep{samanta2026structure}. We separate the answer, the
final response and the reasoning text when a model retries its own attempt.

\paragraph{Reasoning text as input.} A model's reasoning text, its chain of thought, need
not reflect what drives its answer: it can leave out biasing features and hints that changed
the answer \citep{turpin2023unfaithful,chen2025reasoning}, and answers often survive cutting
or corrupting it \citep{lanham2023measuring}. Yet the text does steer the model: partial reasoning fed back to it raises its accuracy and its commitment to an answer,
mainly through relevant content rather than length or a generic reasoning style
\citep{ballon2026probing}. In reasoning models, perturbing the reasoning text hurts most
early on, though models usually recover \citep{vonrecum2026robust}. These studies work within one attempt;
we carry a finished attempt into a retry and separate content from length with two
controls: another problem's reasoning, and unrelated text of the same length.

\paragraph{Sycophancy.} Models often give up correct answers when
challenged: assistants trained with human feedback wrongly admit mistakes
\citep{sharma2024sycophancy}, and a doubting follow-up such as ``Are you sure?'' flips many
answers that were correct \citep{laban2023flipflop,xie2024askagain}. A verifier that judges a correct attempt incorrect poses
the same challenge, so we give the note on correct attempts too, and vary what the retry
sees alongside it, which these studies hold fixed.

\section{Experimental Setup}
\label{sec:setup}
\label{sec:design}

In the main design, every retry gets the same prompt as the first attempt, with one passage added after
the problem. Only that passage changes between conditions; the system prompt, the problem,
the sampling parameters and the output cap stay the same (\xref{Appendix Table}{tab:models}; the cap is 32K to 64K tokens with thinking and 16K without).

\newcommand{\srcrow}[1]{\multicolumn{2}{@{\hspace{0.8em}}p{\dimexpr\columnwidth-0.8em\relax}@{}}{\scriptsize\raggedright\textcolor{black!75}{#1}}}
\begin{table}[t]
\centering\footnotesize\setlength{\tabcolsep}{4pt}
\begin{tabular*}{\columnwidth}{@{}l@{\extracolsep{\fill}}r@{}}
\toprule
Task family & Problems \\
\midrule
Math & 333 \\
\srcrow{AIME, HMMT, BRUMO, SMT and CMIMC 2025--26 \citep{balunovic2025matharena,dekoninck2026matharena}; Omni-MATH \citep{gao2025omnimath}} \\
Multiple choice & 384 \\
\srcrow{GPQA-Diamond \citep{rein2024gpqa}, SuperGPQA \citep{du2025supergpqa}, MMLU-Pro \citep{wang2024mmlupro}, MMLU-Redux 2.0 \citep{gema2025mmlu}} \\
Logic puzzles & 280 \\
\srcrow{knights and knaves, zebra; generated, unique solutions checked with Z3 \citep{demoura2008z3}} \\
\bottomrule
\end{tabular*}
\caption{\textbf{The 997 problems, by task family.}}
\label{tab:attempts}
\end{table}

\paragraph{Models.} A setting is one model with thinking on or off. The seven settings
come from four open-weight families: Qwen3.5-9B \citep{qwen2026card,qwen2026qwen35} and
Gemma-4-26B-A4B \citep{gemma2026gemma4} with thinking on and off, gpt-oss-20b
\citep{openai2025gptoss} with thinking, and Olmo-3-7B-Think and Olmo-3-7B-Instruct
\citep{olmo2025olmo3} (\xref{Appendix Table}{tab:models}). The four settings with thinking on are our \emph{reasoning models}; the three without thinking have no separate final response, so their \cond{full attempt} is the whole response. A scale check repeats the
conditions with two larger models, gpt-oss-120b \citep{openai2025gptoss} and Qwen3.5-27B
\citep[thinking on and off;][]{qwen2026card27b,qwen2026qwen35}, on 537 of the problems (\xref{Appendix}{app:selection}).

\label{sec:conditions}
\paragraph{Conditions.} \xref{Figure}{fig:conditions} shows the conditions with the note; the same passages are also tested without it. The final response usually restates the key steps and ends with the answer. The central comparison is \cond{full attempt~+~note} against \cond{final response~+~note}.
Both carry the same note sentence (``That attempt was judged incorrect.''), so only the
reasoning text differs; with thinking on, the reasoning is most of the attempt (a median of about 15K tokens, 20K in wrong
attempts, against about 600 for the final response). In \cond{answer only~+~note} the note reads ``That answer was judged incorrect.'', and in \cond{note only} ``A
previous attempt at this problem was judged incorrect.'' (\xref{Appendix Figure}{fig:prompts}). A \cond{summary} is the model's own summary of its attempt, asked to stay within 200 words and written in a separate call; attempts whose summary was cut off get no such retry
(\xref{Appendix}{app:policy}). \cond{Summary~+~note} was run with thinking only and after the other results were known; we mark such comparisons with~$^\ddagger$.

The conditions with the note are run on all wrong attempts, where the note is true. They are also run on 200
correct attempts per setting, a harder subset than all correct attempts, where the note is false; there we compare them with \cond{fresh retries} of
the same attempts (\xref{Section}{sec:feedback-results}; \xref{Appendix}{app:fn-sample} describes the sample).
A second design keeps the attempt in the chat history instead: it is the model's earlier reply, with
its reasoning dropped or kept in the place the chat template uses for earlier reasoning, and the note is the next
user message. We ran it with the two larger models and with all reasoning models but Gemma-4, whose retries mostly gave no
answer when its reasoning was kept (\xref{Appendix}{app:central}).

\label{sec:selection}\label{sec:difficulty}
\paragraph{Attempts and retries.} In each setting, the model first makes eight attempts at each of the
997 problems (\xref{Table}{tab:attempts}). For each problem we draw at most one wrong and one
correct attempt, at random among those that finished with a readable answer. From these we
sample up to a fixed number per setting and correctness, stratified by difficulty, which is the share
of the setting's other attempts at the problem that are correct (\xref{Appendix}{app:selection}). This gives 977 wrong and 1,600 correct attempts with thinking on,
1,149 and 1,400 with it off, and 389 and 600 for the scale check (per setting:
\xref{Appendix Table}{tab:studyset}); the three stronger thinking settings (all but Olmo-3-7B-Think) have fewer
wrong attempts, most of them multiple choice. Each sampled attempt is retried twice under
every condition that applies to it, so all conditions are compared on the same attempts. Prompt and output share one context window, so a long passage can cut the retry's
output budget below the output cap; \xref{Section}{sec:layer-results} checks the central comparison at equal budgets.

\label{sec:outcomes}
\paragraph{Metrics.} A retry fixes a wrong attempt when it gives the correct answer, and repeats it when it gives
the same wrong answer. It keeps a correct attempt when it gives the correct answer again, and breaks it
otherwise. So the fix rate is the retry's accuracy on wrong attempts (higher is better) and the break rate its
accuracy loss on correct ones (lower is better); the repeat rate shows how often it follows the attempt. This split into fixes and breaks follows \citet{kumar2025score} and \citet{yang2025confidence}. The grader reads the answer at the end of the final
response (\xref{Appendix}{app:grading}). A retry that hits its output budget, stops inside its reasoning or
gives no readable answer has no answer (3.4\% of retries): like another wrong answer, it is never a fix or a repeat,
and it counts as a break when the attempt was correct. Formally, for an attempt with
answer $v_0$ and correct answer $v^\star$, let $v_X$ be the answer that a retry under condition $X$ gives.
Over the wrong attempts $\mathcal{W}$ and the correct attempts $\mathcal{C}$,
\begin{equation}
\begin{aligned}
\mathrm{fix}_X&=\big\langle\mathbf{1}[v_X=v^\star]\big\rangle_{\mathcal W},\\
\mathrm{repeat}_X&=\big\langle\mathbf{1}[v_X=v_0]\big\rangle_{\mathcal W},\\
\mathrm{break}_X&=\big\langle\mathbf{1}[v_X\neq v^\star]\big\rangle_{\mathcal C},
\end{aligned}
\label{eq:rates}
\end{equation}
where $\langle\cdot\rangle$ averages each attempt's two retries and then the attempts, with the weights given
next.

\paragraph{Analysis.} We pool the four settings with thinking on and, separately, the
three with thinking off. Each attempt is weighted by how often its model got that
problem wrong in that setting (or right, for a correct attempt). With these attempt weights, pooled rates approximate rates over all the models'
attempts at these problems. Settings with more errors weigh more: Olmo-3-7B-Think carries 56\% of the weight
on wrong attempts with thinking on; \xref{Appendix}{app:estimation} also counts every attempt or setting once
and lists the results that change.

\paragraph{Tests.} We compare two conditions by their paired
difference on the same attempts, with a 95\% bootstrap interval over problems,
given in brackets; differences are computed before rounding, so they may differ by 0.1 from those of the rounded rates. Five main comparisons, all in \xref{Section}{sec:layer-results} and listed in \xref{Appendix}{app:estimation}, were set
before any retry on the 997 problems was generated, after a pilot on 382 other problems that no result uses
(\xref{Appendix}{app:problems}). Testing the five with Holm's correction keeps the chance of any
false positive among them at 5\% in each pool; the other comparisons are reported with intervals and without this correction. A non-significant difference does not show that two conditions match, so claims of no difference
rest on an equivalence test. A difference is equivalent to zero when its 90\% interval lies within $\pm5$ points for fixes or
$\pm2$ for breaks, which amounts to two one-sided tests at the 5\% level. A difference that is neither significant nor
equivalent is inconclusive. Both margins are about a fifth to a quarter of the reference rates (a \cond{fresh retry} fixes 19\% and breaks 8--10\%); \xref{Table}{tab:margins} tests each equivalence claim at tighter margins.

\begin{table}[t]
\centering\footnotesize\setlength{\tabcolsep}{3pt}
\begin{tabularx}{\columnwidth}{@{}>{\raggedright\arraybackslash}Xrrr@{}}
\toprule
 Equivalence claim & 90\% interval & Margin & Smallest \\
\midrule
\cond{Final response~+~note} vs \cond{answer only~+~note}, fixes & [$-2.3$, $+3.0$] & 5 & 3.1 \\
\cond{Full attempt} vs \cond{final response}, breaks & [$-1.7$, $-0.8$] & 2 & 1.7 \\
Another problem's vs own reasoning, fixes & [$-2.1$, $+0.9$] & 5 & 2.1 \\
\cond{Note only} vs \cond{fresh retry}, breaks & [$-1.6$, $+1.0$] & 2 & 1.7 \\
\bottomrule
\end{tabularx}
\caption{\textbf{Each equivalence claim also passes at a tighter margin.} Claims of \xref{Section}{sec:results}; points, reasoning models, attempt weights. Smallest: the smallest margin that contains the 90\% interval, rounded up.}
\label{tab:margins}
\end{table}

\section{Results}
\label{sec:results}\label{sec:carrier-results}

The first three subsections answer the three questions of the introduction in turn; \xref{Section}{sec:policy}
combines their fix and break rates into what a retry prompt should show.

\subsection{Showing the reasoning hinders correction}
\label{sec:layer-results}\label{sec:no-note}\label{sec:edits}

With the note, adding the reasoning text to the final response lowers the fix rate of reasoning models from
27.0\% to 8.3\% (the central comparison; \xref{Figure}{fig:conditions}).
We call this difference, 18.6 points [16.0, 21.5], the cost of the reasoning. The cost holds in every setting (\xref{Figure}{fig:central}),
from 11.4 points [5.3, 17.2] for Qwen3.5-9B to 26.6 [20.6, 32.8] for Gemma-4 (fix rates by setting:
\xref{Appendix}{app:central}). Olmo-3-7B-Think carries 56\% of the attempt weight and has the lowest rate in both conditions.
This lowers both pooled rates, but not the cost: counting every setting once, the cost is 19.6 points [16.7, 22.8].
Most of the cost comes from retries that keep the wrong answer:
the repeat rate doubles, from 37\% to 74\%. The rest comes from retries that leave the wrong answer, which are
less often right (31\% against 43\%).

\begin{figure}[t]
\centering
\includegraphics[width=\columnwidth]{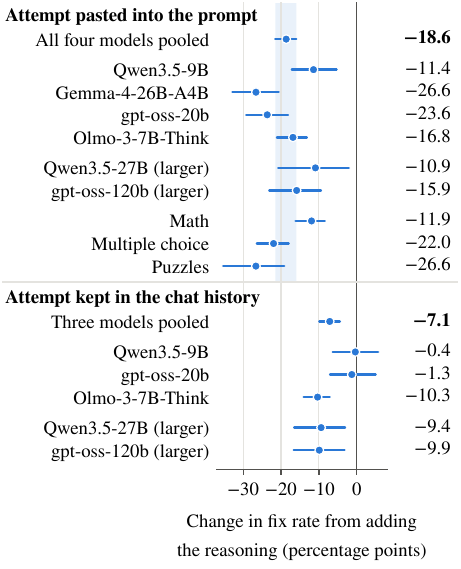}
\caption{\textbf{With the attempt pasted, adding the reasoning lowers fixes for every model and task family; in the
chat history, for three of five models.} Change from \cond{final response~+~note} to \cond{full attempt~+~note}
(thinking, 95\% intervals). Band: the pooled interval. In the chat history, the larger models were run after the other
results were known.}
\label{fig:central}
\end{figure}

\paragraph{Without the note.} Shown without the note, the \cond{full attempt} makes the retry repeat the attempt's answer, right or wrong. With thinking on, 90\% of retries of wrong attempts
give the earlier wrong answer, against 44\% of \cond{fresh retries}; fixes fall from 19.0\% to
1.8\% and breaks from 7.8\% to 1.0\%. The \cond{answer only}, the \cond{final response} and a \cond{summary} each
pull less than the \cond{full attempt} (\xref{Figure}{fig:restatement}), and the pattern holds without thinking. In every main comparison of both
pools, showing the \cond{full attempt} lowers fixes and breaks alike (\xref{Appendix Table}{tab:by-setting}). This pull
is the contextual drag of \citet{cheng2026contextualdrag}, here on a model's own attempt (\xref{Appendix}{app:content}
gives a run with their prompts and compares the model's own attempt with another model's). Compared with
the \cond{final response}, the \cond{full attempt} lowers breaks by another 1.2 points. This difference is detectable but
small: its 90\% interval lies inside our $\pm2$-point equivalence margin.

\begin{figure}[t]
\centering
\includegraphics[width=\columnwidth]{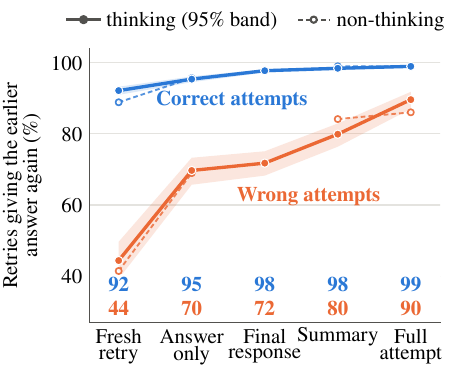}
\caption{\textbf{Every part of the attempt pulls a retry back to the attempt's answer, right or wrong; the \cond{full
attempt} pulls most.} Retries without the note. Printed rates: thinking. Without thinking there is no separate final
response.}
\label{fig:restatement}
\end{figure}

\paragraph{The note's effect.} For reasoning models, the note raises the fix rate, but less than half as much when the retry sees
the reasoning (\xref{Figure}{fig:note}). With the \cond{final response}, the rate rises from 12.0\% to 27.0\%, and the
\cond{answer only} and a \cond{summary}$^\ddagger$ gain about as much (13.5 and 14.3 points). With the \cond{full attempt}, it
rises only from 1.8\% to 8.3\%, by 6.5 points [4.9, 8.2]. Repeats fall from about 70\% to 27\% with the \cond{answer only} and
to 37\% with the \cond{final response}; with the \cond{full attempt}, 74\% of retries still repeat the earlier answer.

\begin{figure}[t]
\centering
\includegraphics[width=\columnwidth]{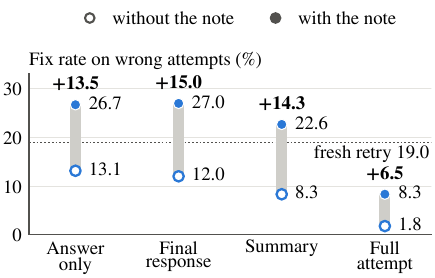}
\caption{\textbf{The note raises the fix rate by only 6.5 points with the \cond{full attempt}, against 13.5 to 15 with
the other three.} Four reasoning models, pooled. \cond{Summary~+~note} was run after the other results were known.}
\label{fig:note}
\end{figure}

The \cond{final response~+~note} thus fixes 8.0 points [4.7, 11.4] more wrong attempts than a \cond{fresh retry}. The
\cond{full attempt~+~note} fixes fewer than \cond{note only}, by 11.4 points with thinking and 7.4 without
(\xref{Appendix Table}{tab:by-setting}); the Qwen models with thinking on are the exception ($+8.9$ points at 9B, $+16.9$ at
27B, over \cond{note only}).

\paragraph{Robustness checks.} The cost holds in each task family and for both larger models
(\xref{Figure}{fig:central}). For Qwen3.5-27B this takes six retries per attempt; with two, the interval includes
zero. The cost also holds under two rewordings of the passage and the note. Little of it comes from the retry's
smaller output budget: at equal budgets, the cost is 17.1 points [14.4, 20.0], 92\% of its size (\xref{Appendix}{app:central}). On the problems that both sizes of a model got wrong, it does not change
detectably with scale (\xref{Appendix Table}{tab:checks}).

\label{sec:placement}
\paragraph{Chat history.} When the attempt stays in the chat history, the cost is smaller and depends on the model. Pooled over
Qwen3.5-9B, gpt-oss-20b and Olmo-3-7B-Think, it is 7.1 points [4.5, 9.9], against 17.2 [14.3, 20.4] for the same attempts
pasted. Olmo-3-7B-Think still loses 10.3 points, while gpt-oss-20b and Qwen3.5-9B show no detectable cost (gpt-oss-20b: 12.9
points [6.7, 18.8] when every attempt counts once; \xref{Appendix}{app:estimation}). Their larger versions$^\ddagger$ do lose
fixes: keeping the reasoning costs Qwen3.5-27B 9.4 points [3.1, 16.5] (six retries per attempt; 10.9 pasted) and gpt-oss-120b
9.9 [3.2, 16.6] (15.9 pasted). So the reasoning detectably lowers fixes in three of the five models. Gemma-4 is left out because
54--80\% of its retries gave no answer in a run that kept its reasoning. For the other models, up to 14\% of the retries with
kept reasoning stop at the context window and count as not fixed (\xref{Appendix}{app:central}).

So seeing the reasoning does not help the retry fix the mistake: in no setting we tested does it raise the fix rate above
that of the \cond{final response}. Pasted, the reasoning pulls the retry back to the attempt's answer, and the note undoes this
only in part.

\begin{figure*}[t]
\centering
\includegraphics[width=\textwidth]{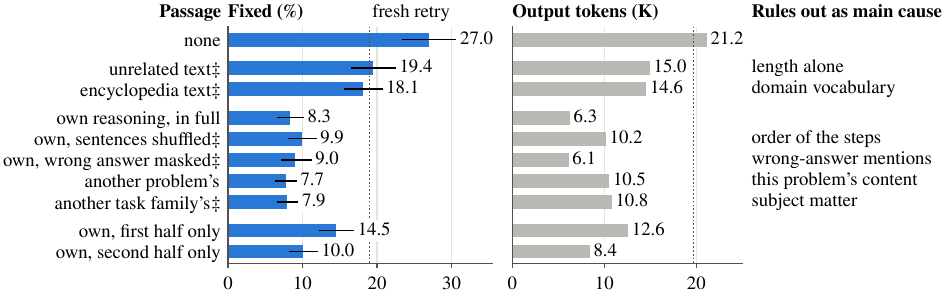}
\caption{\textbf{Every full-length passage of reasoning lowers fixes about as much as the attempt's own; other text of
the same length lowers them less.} Each retry sees the passage, then the attempt's final response and the note
(reasoning models, 95\% intervals). Dotted lines: a \cond{fresh retry}. The shuffled and masked rows use fewer
attempts (\xref{Appendix}{app:content}). $^\ddagger$Run after the other results were known.}
\label{fig:what-pulls}
\end{figure*}

\subsection{Reasoning for another problem also hinders correction}
\label{sec:checks}\label{sec:length}

Does the reasoning hinder correction because of what it says about this problem, or would other reasoning, or any
text of the same length, do the same? Other reasoning does: every full-length passage of reasoning we tried costs 16.8 to
19.2 points, whatever it is about. Other text of the same length costs 7.5 to 8.9 (\xref{Figure}{fig:what-pulls}).

\paragraph{Another problem's reasoning.} The reasoning need not concern this problem. We replace it with
reasoning that the same model wrote for another problem, cut to the same length, and keep the rest of the prompt: the
attempt's final response and the note. Retries then fix 7.7\% of wrong attempts, as few as with the attempt's own reasoning
($-0.6$ points [$-2.3$, $+1.1$]; within 3.3 points under every weighting; \xref{Figure}{fig:what-pulls}). So reasoning
hinders correction even without content about this problem, much as another question's reasoning leaves accuracy flat or
lower within one attempt \citep{ballon2026probing}. Two other causes are ruled out under attempt weights: this
problem's answer leaking into the other reasoning, and retries that answer the other problem (\xref{Appendix}{app:content} also
gives the result when every attempt counts once).

Content about this problem still decides which answer a retry gives. When we replace the answer in the final response with
another wrong answer, 78\% of retries without the note give the original answer, which the reasoning still states, and only
4\% give the new one (every attempt once, five settings; \xref{Appendix}{app:content}).

\paragraph{Unrelated text.} Unrelated text in the same place hinders correction less. We replace the reasoning with unrelated text$^\ddagger$ of
the same token count (the opening of \emph{Pride and Prejudice}) and keep the rest of the
prompt. Retries then fix
19.4\% of wrong attempts (\xref{Figure}{fig:what-pulls}). The passage costs 7.5 points [4.7, 10.4], about two fifths of the reasoning's cost. At equal output budgets
it costs 6.0 [3.3, 9.0], most of it in Gemma-4 and Olmo-3-7B-Think (\xref{Appendix}{app:content}). The
attempt's own reasoning costs 11.1 points [8.9, 13.6] more, and it costs more in each of
the four settings (6.2 to 18.3 points).

\paragraph{Half of the reasoning.} Either half of the reasoning causes most of the cost, and the first half
costs fixes even where it never states the wrong answer. The first half lowers the fix rate from 27.0\% to 14.5\%, by 12.4
points [9.6, 15.3], and the second, where the attempt settles on its answer, to 10.0\%. On the 421 math and multiple-choice
attempts whose first half never states the wrong answer, it still costs 7.3 points [4.1, 10.7].

\paragraph{Which property of reasoning text.} Four further controls$^\ddagger$ rule out domain vocabulary, the order of the steps, mentions of the
wrong answer and the subject matter as the main cause (\xref{Figure}{fig:what-pulls}; \xref{Appendix}{app:content}). Each puts
another passage of the same length in the reasoning's place. With encyclopedia text from the task's domain, retries fix 18.1\%,
about as much as with the unrelated text ($-1.3$ points [$-3.9$, $+1.1$]). The cost stays within 1.7 points of that
of the attempt's own reasoning when its sentences are shuffled, when every mention of the wrong answer is masked, and when the
reasoning was written for a problem of another task family. Two things remain open: the same model wrote every reasoning passage, so style and authorship are not separated, and the
encyclopedia text has few formulas, so symbols are not controlled.

\paragraph{Shorter retries.} A retry shown full-length reasoning also writes less, whatever the reasoning is about:
6K to 11K output tokens on average, against 15K after the other two texts and 21K without a passage
(\xref{Figure}{fig:what-pulls}). It seems to take the
reasoning as work already done. But shorter retries do not explain the whole cost. In the pasted prompt, a longer retry of the same attempt is not more
often right. In the chat history, kept reasoning shortens the retries of Qwen3.5-9B by about a third without a detectable cost, and those of Qwen3.5-27B by only 14\%, at a cost
of 9.4 points (\xref{Appendix}{app:central}). Why reasoning text has this effect remains open.

\subsection{A false note does the most damage with the answer only}
\label{sec:feedback-results}

\begin{table}[t]
\centering\footnotesize
\setlength{\tabcolsep}{2pt}
\begin{tabular*}{\columnwidth}{@{}l@{\extracolsep{\fill}}rrrrr@{}}
\toprule
 & Fresh & Note & Answer & Final & Full \\
 & retry & only & only & response & attempt \\
 & & & + note & + note & + note \\
\cmidrule(r){2-2}\cmidrule(l){3-6}
 & \scriptsize breaks (\%) & \multicolumn{4}{c}{\scriptsize extra breaks (points)} \\
\midrule
\multicolumn{6}{@{}l}{\textit{Thinking}} \\
\hspace{0.6em}All tasks & 9.9 & $-0.4$ & \cellcolor{harm!37}$\mathbf{+24.7}$ & \cellcolor{harm!12}$\mathbf{+7.8}$ & $-0.1$ \\
\hspace{0.6em}Multiple choice & 12.6 & $+0.3$ & \cellcolor{harm!63}$\mathbf{+42.1}$ & \cellcolor{harm!46}$\mathbf{+30.4}$ & \cellcolor{harm!15}$\mathbf{+10.2}$ \\
\hspace{0.6em}Math & 8.3 & $-0.5$ & \cellcolor{harm!33}$\mathbf{+21.7}$ & $-1.5$ & $\mathbf{-3.5}$ \\
\hspace{0.6em}Puzzles & 11.0 & $-1.6$ & $-2.8$ & $-2.4$ & $\mathbf{-9.1}$ \\
\multicolumn{6}{@{}l}{\textit{Non-thinking}} \\
\hspace{0.6em}All tasks & 15.4 & $-0.3$ & \cellcolor{harm!31}$\mathbf{+20.9}$ & -- & $\mathbf{-6.3}$ \\
\bottomrule
\end{tabular*}

\caption{\textbf{A false note does the most damage with the \cond{answer only}, and mostly on multiple choice.} A
break is a retry that loses the correct answer or gives no answer; extra breaks are measured against \cond{fresh
retries} of the same correct attempts. Bold: the 95\% interval excludes zero; --: no separate final response.}
\label{tab:false-note}
\end{table}

So far the note has been true. On correct attempts it is false, as when a verifier rejects a correct attempt, and the pull
back to the attempt's answer could help. We compare each condition with \cond{fresh retries} of the same 200 correct attempts
per setting, which break 9.9\% of them (a harder subset than all correct attempts; \xref{Appendix}{app:fn-sample} reweights it).
We call the extra breaks over a \cond{fresh retry} the damage of the false note. For reasoning models,
\cond{answer only~+~note} breaks 24.7 points [20.7, 28.9] more correct attempts than a \cond{fresh retry}, the
\cond{final response~+~note} just 7.8 points [5.0, 11.0] more, and the \cond{full attempt~+~note} not detectably more ($-0.1$
points, inconclusive by our margin; \xref{Table}{tab:false-note}). So retries keep 65.3\% of these attempts when they see only
the answer, 82.2\% when they see the \cond{final response} and 90.2\% when they see the \cond{full attempt}
(\xref{Table}{tab:policy}). On its own, the false note does no damage: \cond{note only} changes breaks by $-0.4$ points,
equivalent to zero by our margin.

When every attempt counts once, the \cond{full attempt~+~note} breaks 12.8 points fewer correct attempts than a
\cond{fresh retry}, because hard problems, on which \cond{fresh retries} break most, then count for more. Without thinking,
\cond{answer only~+~note} adds 20.9 points.

\paragraph{No answer or another answer.} Of the 24.7 points that \cond{answer only~+~note} adds, 14.0 come from retries that give no
answer, nearly all because they hit the output cap, and 10.7 from retries that move to another answer. Counting only retries that
give an answer, it still adds 13.8 points [10.3, 17.8], against 7.3 for the \cond{final response~+~note}. The gap between these two
conditions depends on the way of counting (\xref{Appendix Table}{tab:counting}). It is 16.9 points in our break rate, which counts
a retry without an answer as a break, and 6.3 when such retries are left out (on the 692 attempts where both conditions give an
answer). When only moves to another answer count, it is 3.9. The two notes also differ in
one word (``That answer'' against ``That attempt''), but swapping them$^\ddagger$
leaves the gap at about 15 points (\xref{Appendix}{app:false-note}).

\paragraph{Tasks and models.} The damage depends on the task and the model. On multiple choice, where it is
largest (\xref{Table}{tab:false-note}), \cond{answer only~+~note} mostly makes the retry move to another option (34.2 of 42.1
points), and even the \cond{final response~+~note} does damage. In math, nearly all of it comes from retries that hit the output
cap without giving an answer (20.1 of 21.7 points with \cond{answer only~+~note}). On puzzles no condition does
damage, perhaps because a candidate solution can be checked against the clues. Across models, the damage is concentrated
in the Gemma-4 and Qwen3.5 settings. There it is 27.5 to 57.9 points with \cond{answer only~+~note}, and in Qwen3.5-9B with
thinking it is 11.1 points [5.1, 17.2] even with the \cond{full attempt~+~note}. For gpt-oss-20b and the Olmo models,
\cond{answer only~+~note} changes breaks by $-5.1$ to $+4.1$ points (\xref{Appendix Table}{tab:false-note-setting}).

\paragraph{Chat history.} In the chat history, keeping the reasoning does little, if anything, to protect correct answers from
a false note. Compared with dropping it, keeping it raises breaks by 3.3 points [0.1, 7.1] pooled over the three models ($-2.3$
[$-5.3$, $+0.9$] when every attempt counts once). This is mostly because Olmo-3-7B-Think's retries then stop more often inside
reasoning of their own; when those retries are continued with that reasoning closed, the change is $-1.0$ [$-3.2$, $+1.2$],
inconclusive by our margin.

\subsection{A retry prompt should not show the reasoning}
\label{sec:policy}

\begin{table}[t]
\centering\footnotesize
\setlength{\tabcolsep}{1.5pt}
\begin{tabular*}{\columnwidth}{@{}l@{\extracolsep{\fill}}rr>{\raggedleft\arraybackslash}p{34pt}>{\raggedleft\arraybackslash}p{34pt}@{}}
\toprule
 & Wrong & Correct & \multicolumn{2}{c}{Rejected but correct} \\
\cmidrule(l){4-5}
The retry sees & fixed & kept & 1 in 4 & 1 in 2 \\
\midrule
Fresh retry & 19.0 & 90.1 & 36.7 & 54.5 \\
Note only & 19.7 & 90.4 & 37.4 & 55.1 \\
Answer only + note & 26.7 & 65.3 & 36.3 & 46.0 \\
Final response + note & 27.0 & 82.2 & 40.8 & 54.6 \\
Summary + note & 22.6 & 82.8 & 37.7 & 52.7 \\
Full attempt + note & 8.3 & 90.2 & 28.8 & 49.3 \\
\bottomrule
\end{tabular*}

\caption{\textbf{When at most one in four rejected attempts is in fact correct, the \cond{final response~+~note}
leaves the most retries correct.} Reasoning models, \%. Fixed: wrong attempts, true note; kept: correct attempts,
false note. Last two columns: retries correct when one in four, or one in two, of the rejected attempts is in fact
correct (\xref{Equation}{eq:policy}). \cond{Summary~+~note} was run after the other results were known.}
\label{tab:policy}
\end{table}

In the pasted prompt, the reasoning costs fixes but protects correct answers. Which effect is larger depends on how many of
the verifier's rejections are right. When at most one in four rejected attempts is in fact correct, the
\cond{final response~+~note} leaves the most retries
correct and the \cond{full attempt~+~note} the fewest (\xref{Table}{tab:policy}). We compute this from the fix and break rates
reported above, without new retries. If a share $q$ of the attempts that a verifier rejects is in fact correct (not the
verifier's error rate over all attempts), retrying them under condition $X$ leaves
\begin{equation}
A_X(q)=(1-q)\,\mathrm{fix}_X+q\,(1-\mathrm{break}_X)
\label{eq:policy}
\end{equation}
of the retries correct. Here $\mathrm{break}_X$ is the break rate under the false note, and both rates are held fixed as $q$ varies
(\xref{Appendix}{app:policy}). We use the pasted prompt and pool the four reasoning models. Showing the attempt without the note is left out: it fixes fewer wrong attempts than a \cond{fresh retry}
(\xref{Figure}{fig:note}).

\paragraph{Which conditions lose.} Two conditions do worse than another on one rate and no better on the other. \cond{Answer only~+~note} keeps far
fewer correct answers than the \cond{final response~+~note} and fixes no more (\xref{Table}{tab:margins}). The
\cond{full attempt~+~note} fixes less than half as many wrong attempts as \cond{note only} and keeps no more (\xref{Table}{tab:policy}).
A \cond{summary~+~note}$^\ddagger$ also trails the \cond{final response~+~note}: on the same attempts it
fixes 4.0 points [0.8, 7.2] fewer wrong attempts, breaks about as many correct ones (inconclusive by our
margin), and needs an extra call to write the summary.
A \cond{fresh retry} and \cond{note only} are within a point of each other on both rates
(\xref{Appendix Figure}{fig:frontier}).

\paragraph{Where the final response and the note lead.} The \cond{final response~+~note} leads as long as $q$ is below about 0.47 (point estimate; \xref{Appendix}{app:policy}).
At $q = 0.25$, it leaves 40.8\% of retries correct, 4.0 points [1.5, 6.9] more than a \cond{fresh retry} and 3.4 [0.8, 6.2]
more than \cond{note only}. Beyond 0.47, \cond{note only} or a \cond{fresh retry} does better.

\paragraph{Real verifiers, more retries and feedback.} Showing the reasoning also lowers accuracy in three separate
checks (\xref{Appendix}{app:verifiers}). First, we take the attempts that three real verifiers$^\ddagger$ reject: two votes among
other first attempts at the problem, by the same setting or by the other three, and gpt-oss-120b judging without the reference
answer. Of these attempts, a share $q$ of 0.16, 0.17 and 0.32 is in fact correct. On them, the retries reported above are correct
12.5, 13.5 and 14.1 points less often with the \cond{full attempt~+~note} than with the \cond{final response~+~note}, which is
not detectably better than a \cond{fresh retry} here ($+0.8$ to $+2.9$): a \cond{fresh retry} fixes more of the wrong attempts
that these verifiers reject than of those in our sample. Second, in new chains$^\ddagger$ of up to three retries, each after a
wrong one, the latest attempt's reasoning costs 19.6 points [15.4, 23.8], and the reasoning of all earlier attempts 28.2 [23.9,
32.7], against their final responses. Third, when the note is followed by the clues that the answer violates$^\ddagger$ (129
puzzle attempts), the reasoning still costs 19.2 points [13.5, 26.6].

\paragraph{Why three in four.} Showing the reasoning pays off only when many rejected attempts are in fact correct. In the pasted prompt it does protect
correct answers: the \cond{full attempt~+~note} keeps 8.0 points [5.7, 10.3] more of them than the \cond{final response~+~note}.
But it fixes 18.6 points fewer wrong attempts. So it catches up only at $q = 0.70$ [0.63, 0.77]. On the attempts that the
real verifiers reject, whose correct answers are harder to keep without the reasoning, it catches up at 0.38 to 0.58
(\xref{Appendix}{app:policy}, \xref{Table}{tab:verifiers}). When at least three in four rejections are right, $q$ is at most
0.25, below all of these.

\paragraph{What the comparison assumes.} The comparison assumes that a retry gets as much room to write as the first attempt had, and that the prompt is built from
the attempt, not the chat history (\xref{Section}{sec:placement}). When retries are capped at 16K output tokens$^\ddagger$ (ours
at 32K to 64K), many of those shown only the final response cannot finish. At $q = 0.25$, the \cond{full attempt~+~note} then
leaves more retries correct (26.4\% against 22.6\%). When the first attempts also fit into 16K tokens,
the \cond{final response~+~note} still leads (\xref{Appendix}{app:retry-rules}).

\section{Conclusion}
\label{sec:conclusion}

We asked which parts of an attempt judged incorrect a retry should see. Across four families of
open-weight reasoning models, showing the reasoning text hinders correction: with it,
more retries repeat the attempt's wrong answer instead of fixing it. If the attempt stays in the chat
history rather than being pasted into the prompt, the reasoning detectably lowers fixes in three of the five models we tested.
Reasoning text hinders correction even when written for another problem, while unrelated text of
the same length hinders it less. When a correct attempt is wrongly judged incorrect, retries shown the
final response or the reasoning mostly keep the correct answer, while in the Gemma-4 and Qwen3.5 settings those shown only the answer often
lose it. The reasoning also lowers accuracy with three real verifiers and across up to three retries. As long as at least three
in four of the verifier's rejections are right, a retry prompt built from the attempt should therefore not show the reasoning. The final response with the note, or
nothing of the attempt, leaves more retries correct.

\section*{Limitations}
We tested a binary note, feedback that names the violated clues (on puzzles only, where they can be found automatically)
and up to three retries, with open-weight models from 7B to 120B and
on attempts that finished with a readable answer. If a retry gets much less room to write than the first attempt had, the
recommendation can reverse (\xref{Section}{sec:policy}). In the main design the attempt is
pasted into the prompt; we ran the chat-history design with three reasoning models and two larger ones. The comparison of conditions in \xref{Section}{sec:policy} combines the measured
rates, and the real verifiers select from stored retries; neither was tested in a deployed system. The study is
behavioural: it shows how retries respond to each part of the attempt, not why.
Correctness comes from an automatic grader that we did not check by hand; the grading
errors we found barely change the results (\xref{Appendix}{app:grading}). Finally, the
false-note test uses 200 correct attempts per setting that over-represent hard problems
in most settings; reweighted to match all correct attempts, the false note does somewhat
more damage (\xref{Appendix}{app:fn-sample}).

\bibliography{references}

\begin{thebibliography}{47}
\providecommand{\natexlab}[1]{#1}

\bibitem[{{Ai2}(2025)}]{olmo2025card}
{Ai2}. 2025.
\newblock {Olmo-3-7B-Think}.
\newblock \url{https://huggingface.co/allenai/Olmo-3-7B-Think}.
\newblock Hugging Face model card and chat template.

\bibitem[{{Anthropic}(2026)}]{anthropic2026thinking}
{Anthropic}. 2026.
\newblock Thinking.
\newblock \url{https://platform.claude.com/docs/en/build-with-claude/thinking}.
\newblock Claude Developer Platform documentation.

\bibitem[{Austen(1813)}]{austen1813pride}
Jane Austen. 1813.
\newblock \emph{Pride and Prejudice}.
\newblock T. Egerton, London.

\bibitem[{Ballon et~al.(2026)Ballon, Verbeken, Ginis, and
  Algaba}]{ballon2026probing}
Marthe Ballon, Brecht~F. Verbeken, Vincent Ginis, and Andres Algaba. 2026.
\newblock Probing the trajectories of reasoning traces in large language
  models.
\newblock In \emph{Advances in Neural Information Processing Systems
  (Evaluations and Datasets Track)}, volume~39.

\bibitem[{Balunovi{\'c} et~al.(2025)Balunovi{\'c}, Dekoninck, Petrov,
  Jovanovi{\'c}, and Vechev}]{balunovic2025matharena}
Mislav Balunovi{\'c}, Jasper Dekoninck, Ivo Petrov, Nikola Jovanovi{\'c}, and
  Martin Vechev. 2025.
\newblock \href {https://doi.org/10.52202/085713-0679} {{MathArena}: Evaluating
  {LLMs} on uncontaminated math competitions}.
\newblock In \emph{Advances in Neural Information Processing Systems (Datasets
  and Benchmarks Track)}, volume~38.

\bibitem[{Cao et~al.(2026)Cao, Wang, Qin, Zhang, and
  Xie}]{cao2026metacognitive}
Qi~Cao, Yufan Wang, Peijia Qin, Shuhao Zhang, and Pengtao Xie. 2026.
\newblock \href {https://arxiv.org/abs/2605.14186} {{LLMs} know when they know,
  but do not act on it: A metacognitive harness for test-time scaling}.
\newblock \emph{Preprint}, arXiv:2605.14186.

\bibitem[{Chen et~al.(2025)Chen, Benton, Radhakrishnan, Uesato, Denison,
  Schulman, Somani, Hase, Wagner, Roger, Mikulik, Bowman, Leike, Kaplan, and
  Perez}]{chen2025reasoning}
Yanda Chen, Joe Benton, Ansh Radhakrishnan, Jonathan Uesato, Carson Denison,
  John Schulman, Arushi Somani, Peter Hase, Misha Wagner, Fabien Roger, Vlad
  Mikulik, Samuel~R. Bowman, Jan Leike, Jared Kaplan, and Ethan Perez. 2025.
\newblock \href {https://arxiv.org/abs/2505.05410} {Reasoning models don't
  always say what they think}.
\newblock \emph{Preprint}, arXiv:2505.05410.

\bibitem[{Cheng et~al.(2026)Cheng, Zhu, Zhao, and
  Arora}]{cheng2026contextualdrag}
Yun Cheng, Xingyu Zhu, Haoyu Zhao, and Sanjeev Arora. 2026.
\newblock \href {https://arxiv.org/abs/2602.04288} {Contextual drag: How errors
  in the context affect {LLM} reasoning}.
\newblock \emph{Preprint}, arXiv:2602.04288.

\bibitem[{de~Moura and Bj{\o}rner(2008)}]{demoura2008z3}
Leonardo de~Moura and Nikolaj Bj{\o}rner. 2008.
\newblock \href {https://doi.org/10.1007/978-3-540-78800-3_24} {{Z3}: An
  efficient {SMT} solver}.
\newblock In \emph{Tools and Algorithms for the Construction and Analysis of
  Systems (TACAS)}, volume 4963 of \emph{Lecture Notes in Computer Science},
  pages 337--340. Springer.

\bibitem[{Dekoninck et~al.(2026)Dekoninck, Jovanovi{\'c}, Gehrunger,
  R{\"o}gnvaldsson, Petrov, Sun, and Vechev}]{dekoninck2026matharena}
Jasper Dekoninck, Nikola Jovanovi{\'c}, Tim Gehrunger, K{\'a}ri
  R{\"o}gnvaldsson, Ivo Petrov, Chenhao Sun, and Martin Vechev. 2026.
\newblock \href {https://arxiv.org/abs/2605.00674} {Beyond benchmarks:
  {MathArena} as an evaluation platform for mathematics with {LLMs}}.
\newblock \emph{Preprint}, arXiv:2605.00674.

\bibitem[{Du et~al.(2025)Du, Yao, Ma et~al.}]{du2025supergpqa}
Xeron Du, Yifan Yao, Kaijing Ma, et~al. 2025.
\newblock {SuperGPQA}: Scaling {LLM} evaluation across 285 graduate
  disciplines.
\newblock In \emph{Advances in Neural Information Processing Systems (Datasets
  and Benchmarks Track)}, volume~38.

\bibitem[{Gao et~al.(2025)Gao, Song, Yang, Cai, Miao, Dong, Li, Ma, Chen, Xu,
  Tang, Wang, Zan, Quan, Zhang, Sha, Zhang, Ren, Liu, and
  Chang}]{gao2025omnimath}
Bofei Gao, Feifan Song, Zhe Yang, Zefan Cai, Yibo Miao, Qingxiu Dong, Lei Li,
  Chenghao Ma, Liang Chen, Runxin Xu, Zhengyang Tang, Benyou Wang, Daoguang
  Zan, Shanghaoran Quan, Ge~Zhang, Lei Sha, Yichang Zhang, Xuancheng Ren,
  Tianyu Liu, and Baobao Chang. 2025.
\newblock {Omni-MATH}: A universal olympiad level mathematic benchmark for
  large language models.
\newblock In \emph{The Thirteenth International Conference on Learning
  Representations}.

\bibitem[{Gema et~al.(2025)Gema, Leang, Hong, Devoto, Mancino, Saxena, He,
  Zhao, Du, Madani, Barale, McHardy, Harris, Kaddour, van Krieken, and
  Minervini}]{gema2025mmlu}
Aryo~Pradipta Gema, Joshua Ong~Jun Leang, Giwon Hong, Alessio Devoto, Alberto
  Carlo~Maria Mancino, Rohit Saxena, Xuanli He, Yu~Zhao, Xiaotang Du, Mohammad
  Reza~Ghasemi Madani, Claire Barale, Robert McHardy, Joshua Harris, Jean
  Kaddour, Emile van Krieken, and Pasquale Minervini. 2025.
\newblock \href {https://doi.org/10.18653/v1/2025.naacl-long.262} {Are we done
  with {MMLU}?}
\newblock In \emph{Proceedings of the 2025 Conference of the Nations of the
  Americas Chapter of the Association for Computational Linguistics: Human
  Language Technologies (Volume 1: Long Papers)}, pages 5069--5096.

\bibitem[{{Gemma Team}(2026)}]{gemma2026gemma4}
{Gemma Team}. 2026.
\newblock \href {https://arxiv.org/abs/2607.02770} {{Gemma} 4 technical
  report}.
\newblock \emph{Preprint}, arXiv:2607.02770.

\bibitem[{{Google}(2026)}]{gemma2026prompt}
{Google}. 2026.
\newblock Gemma 4 prompt formatting.
\newblock \url{https://ai.google.dev/gemma/docs/core/prompt-formatting-gemma4}.
\newblock Gemma documentation, last updated 3 June 2026.

\bibitem[{{Google DeepMind}(2026)}]{gemma2026card}
{Google DeepMind}. 2026.
\newblock {Gemma-4-26B-A4B-it}.
\newblock \url{https://huggingface.co/google/gemma-4-26B-A4B-it}.
\newblock Hugging Face model card and chat template.

\bibitem[{Huang et~al.(2024)Huang, Chen, Mishra, Zheng, Yu, Song, and
  Zhou}]{huang2024cannot}
Jie Huang, Xinyun Chen, Swaroop Mishra, Huaixiu~Steven Zheng, Adams~Wei Yu,
  Xinying Song, and Denny Zhou. 2024.
\newblock Large language models cannot self-correct reasoning yet.
\newblock In \emph{The Twelfth International Conference on Learning
  Representations}.

\bibitem[{{Hugging Face}(2026)}]{mathverify}
{Hugging Face}. 2026.
\newblock {Math-Verify}: A robust mathematical expression evaluation system.
\newblock \url{https://github.com/huggingface/Math-Verify}.
\newblock Version 0.9.0.

\bibitem[{Jiang et~al.(2025)Jiang, Zhang, Wang, Andrews, and
  Khashabi}]{jiang2025feedback}
Dongwei Jiang, Bowei Zhang, Andrew Wang, Nicholas Andrews, and Daniel Khashabi.
  2025.
\newblock \href {https://doi.org/10.52202/085713-1831} {{Feedback Friction}:
  {LLMs} struggle to fully incorporate external feedback}.
\newblock In \emph{Advances in Neural Information Processing Systems},
  volume~38.

\bibitem[{Kamoi et~al.(2024)Kamoi, Zhang, Zhang, Han, and
  Zhang}]{kamoi2024when}
Ryo Kamoi, Yusen Zhang, Nan Zhang, Jiawei Han, and Rui Zhang. 2024.
\newblock \href {https://doi.org/10.1162/tacl_a_00713} {When can {LLMs}
  actually correct their own mistakes? {A} critical survey of self-correction
  of {LLMs}}.
\newblock \emph{Transactions of the Association for Computational Linguistics},
  12:1417--1440.

\bibitem[{Kumar et~al.(2025)Kumar, Zhuang, Agarwal, Su, Co-Reyes, Singh,
  Baumli, Iqbal, Bishop, Roelofs, Zhang, McKinney, Shrivastava, Paduraru,
  Tucker, Precup, Behbahani, and Faust}]{kumar2025score}
Aviral Kumar, Vincent Zhuang, Rishabh Agarwal, Yi~Su, John~D. Co-Reyes, Avi
  Singh, Kate Baumli, Shariq Iqbal, Colton Bishop, Rebecca Roelofs, Lei~M.
  Zhang, Kay McKinney, Disha Shrivastava, Cosmin Paduraru, George Tucker, Doina
  Precup, Feryal Behbahani, and Aleksandra Faust. 2025.
\newblock Training language models to self-correct via reinforcement learning.
\newblock In \emph{The Thirteenth International Conference on Learning
  Representations}.

\bibitem[{Kwon et~al.(2023)Kwon, Li, Zhuang, Sheng, Zheng, Yu, Gonzalez, Zhang,
  and Stoica}]{kwon2023vllm}
Woosuk Kwon, Zhuohan Li, Siyuan Zhuang, Ying Sheng, Lianmin Zheng, Cody~Hao Yu,
  Joseph~E. Gonzalez, Hao Zhang, and Ion Stoica. 2023.
\newblock \href {https://doi.org/10.1145/3600006.3613165} {Efficient memory
  management for large language model serving with {PagedAttention}}.
\newblock In \emph{Proceedings of the 29th Symposium on Operating Systems
  Principles}, pages 611--626.

\bibitem[{Laban et~al.(2026)Laban, Hayashi, Zhou, and Neville}]{laban2026lost}
Philippe Laban, Hiroaki Hayashi, Yingbo Zhou, and Jennifer Neville. 2026.
\newblock {LLMs} get lost in multi-turn conversation.
\newblock In \emph{The Fourteenth International Conference on Learning
  Representations}.

\bibitem[{Laban et~al.(2023)Laban, Murakhovs'ka, Xiong, and
  Wu}]{laban2023flipflop}
Philippe Laban, Lidiya Murakhovs'ka, Caiming Xiong, and Chien-Sheng Wu. 2023.
\newblock \href {https://arxiv.org/abs/2311.08596} {Are you sure? {Challenging}
  {LLMs} leads to performance drops in the {FlipFlop} experiment}.
\newblock \emph{Preprint}, arXiv:2311.08596.

\bibitem[{Lanham et~al.(2023)Lanham, Chen, Radhakrishnan
  et~al.}]{lanham2023measuring}
Tamera Lanham, Anna Chen, Ansh Radhakrishnan, et~al. 2023.
\newblock \href {https://arxiv.org/abs/2307.13702} {Measuring faithfulness in
  chain-of-thought reasoning}.
\newblock \emph{Preprint}, arXiv:2307.13702.

\bibitem[{Liu et~al.(2025)Liu, Wang, Li, Xu, Lu, Liu, Sil, and
  Li}]{liu2025tryagain}
Licheng Liu, Zihan Wang, Linjie Li, Chenwei Xu, Yiping Lu, Han Liu, Avirup Sil,
  and Manling Li. 2025.
\newblock \href {https://arxiv.org/abs/2507.14295} {A simple ``try again'' can
  elicit multi-turn {LLM} reasoning}.
\newblock \emph{Preprint}, arXiv:2507.14295.

\bibitem[{Madaan et~al.(2023)Madaan, Tandon, Gupta, Hallinan, Gao, Wiegreffe,
  Alon, Dziri, Prabhumoye, Yang, Gupta, Majumder, Hermann, Welleck,
  Yazdanbakhsh, and Clark}]{madaan2023selfrefine}
Aman Madaan, Niket Tandon, Prakhar Gupta, Skyler Hallinan, Luyu Gao, Sarah
  Wiegreffe, Uri Alon, Nouha Dziri, Shrimai Prabhumoye, Yiming Yang, Shashank
  Gupta, Bodhisattwa~Prasad Majumder, Katherine Hermann, Sean Welleck, Amir
  Yazdanbakhsh, and Peter Clark. 2023.
\newblock {Self-Refine}: Iterative refinement with self-feedback.
\newblock In \emph{Advances in Neural Information Processing Systems},
  volume~36, pages 46534--46594.

\bibitem[{{MiniMax}(2025{\natexlab{a}})}]{minimax2025interleaved}
{MiniMax}. 2025{\natexlab{a}}.
\newblock Interleaved thinking unlocks reliable {MiniMax-M2} agentic
  capability.
\newblock
  \url{https://www.minimax.io/news/why-is-interleaved-thinking-important-for-m2}.

\bibitem[{{MiniMax}(2025{\natexlab{b}})}]{minimax2025m2card}
{MiniMax}. 2025{\natexlab{b}}.
\newblock {MiniMax-M2}.
\newblock \url{https://huggingface.co/MiniMaxAI/MiniMax-M2}.
\newblock Hugging Face model card and chat template.

\bibitem[{Olausson et~al.(2024)Olausson, Inala, Wang, Gao, and
  Solar-Lezama}]{olausson2024selfrepair}
Theo~X. Olausson, Jeevana~Priya Inala, Chenglong Wang, Jianfeng Gao, and
  Armando Solar-Lezama. 2024.
\newblock Is self-repair a silver bullet for code generation?
\newblock In \emph{The Twelfth International Conference on Learning
  Representations}.

\bibitem[{{OpenAI}(2025{\natexlab{a}})}]{openai2025gptoss}
{OpenAI}. 2025{\natexlab{a}}.
\newblock \href {https://arxiv.org/abs/2508.10925} {gpt-oss-120b \& gpt-oss-20b
  model card}.
\newblock \emph{Preprint}, arXiv:2508.10925.

\bibitem[{{OpenAI}(2025{\natexlab{b}})}]{openai2025rawcot}
{OpenAI}. 2025{\natexlab{b}}.
\newblock How to handle the raw chain of thought in gpt-oss.
\newblock
  \url{https://developers.openai.com/cookbook/articles/gpt-oss/handle-raw-cot}.
\newblock OpenAI Cookbook.

\bibitem[{{OpenAI}(2025{\natexlab{c}})}]{openai2025harmony}
{OpenAI}. 2025{\natexlab{c}}.
\newblock {OpenAI} harmony response format.
\newblock \url{https://developers.openai.com/cookbook/articles/openai-harmony}.
\newblock OpenAI Cookbook.

\bibitem[{{Qwen Team}(2026{\natexlab{a}})}]{qwen2026card27b}
{Qwen Team}. 2026{\natexlab{a}}.
\newblock {Qwen3.5-27B}.
\newblock \url{https://huggingface.co/Qwen/Qwen3.5-27B}.
\newblock Hugging Face model card and chat template.

\bibitem[{{Qwen Team}(2026{\natexlab{b}})}]{qwen2026card}
{Qwen Team}. 2026{\natexlab{b}}.
\newblock {Qwen3.5-9B}.
\newblock \url{https://huggingface.co/Qwen/Qwen3.5-9B}.
\newblock Hugging Face model card and chat template.

\bibitem[{{Qwen Team}(2026{\natexlab{c}})}]{qwen2026qwen35}
{Qwen Team}. 2026{\natexlab{c}}.
\newblock {Qwen3.5}: Towards native multimodal agents.
\newblock
  \url{https://www.alibabacloud.com/blog/qwen3-5-towards-native-multimodal-agents_602894}.

\bibitem[{Rein et~al.(2024)Rein, Hou, Stickland, Petty, Pang, Dirani, Michael,
  and Bowman}]{rein2024gpqa}
David Rein, Betty~Li Hou, Asa~Cooper Stickland, Jackson Petty, Richard~Yuanzhe
  Pang, Julien Dirani, Julian Michael, and Samuel~R. Bowman. 2024.
\newblock {GPQA}: A graduate-level {Google}-proof {Q\&A} benchmark.
\newblock In \emph{First Conference on Language Modeling}.

\bibitem[{Samanta et~al.(2026)Samanta, Magesh, Jain, Asadi, Yu, Jiang, Vidolov,
  Hassani, Sajda, Bhandari, and Efroni}]{samanta2026structure}
Ankur Samanta, Akshayaa Magesh, Ayush Jain, Kavosh Asadi, Youliang Yu,
  Daniel~R. Jiang, Boris Vidolov, Kaveh Hassani, Paul Sajda, Jalaj Bhandari,
  and Yonathan Efroni. 2026.
\newblock Structure enables effective self-localization of errors in {LLMs}.
\newblock In \emph{Proceedings of the 43rd International Conference on Machine
  Learning}, volume 306 of \emph{Proceedings of Machine Learning Research},
  pages 107412--107440. PMLR.

\bibitem[{Sharma et~al.(2024)Sharma, Tong, Korbak, Duvenaud, Askell, Bowman,
  Cheng, Durmus, Hatfield-Dodds, Johnston, Kravec, Maxwell, McCandlish,
  Ndousse, Rausch, Schiefer, Yan, Zhang, and Perez}]{sharma2024sycophancy}
Mrinank Sharma, Meg Tong, Tomasz Korbak, David Duvenaud, Amanda Askell,
  Samuel~R. Bowman, Newton Cheng, Esin Durmus, Zac Hatfield-Dodds, Scott~R.
  Johnston, Shauna Kravec, Timothy Maxwell, Sam McCandlish, Kamal Ndousse,
  Oliver Rausch, Nicholas Schiefer, Da~Yan, Miranda Zhang, and Ethan Perez.
  2024.
\newblock Towards understanding sycophancy in language models.
\newblock In \emph{The Twelfth International Conference on Learning
  Representations}.

\bibitem[{Shinn et~al.(2023)Shinn, Cassano, Gopinath, Narasimhan, and
  Yao}]{shinn2023reflexion}
Noah Shinn, Federico Cassano, Ashwin Gopinath, Karthik Narasimhan, and Shunyu
  Yao. 2023.
\newblock Reflexion: Language agents with verbal reinforcement learning.
\newblock In \emph{Advances in Neural Information Processing Systems},
  volume~36, pages 8634--8652.

\bibitem[{{Team Olmo} et~al.(2025){Team Olmo}, Ettinger, Bertsch
  et~al.}]{olmo2025olmo3}
{Team Olmo}, Allyson Ettinger, Amanda Bertsch, et~al. 2025.
\newblock \href {https://arxiv.org/abs/2512.13961} {{Olmo} 3}.
\newblock \emph{Preprint}, arXiv:2512.13961.

\bibitem[{Turpin et~al.(2023)Turpin, Michael, Perez, and
  Bowman}]{turpin2023unfaithful}
Miles Turpin, Julian Michael, Ethan Perez, and Samuel~R. Bowman. 2023.
\newblock Language models don't always say what they think: Unfaithful
  explanations in chain-of-thought prompting.
\newblock In \emph{Advances in Neural Information Processing Systems},
  volume~36, pages 74952--74965.

\bibitem[{von Recum et~al.(2026)von Recum, Girrbach, and
  Akata}]{vonrecum2026robust}
Alexander von Recum, Leander Girrbach, and Zeynep Akata. 2026.
\newblock Are reasoning {LLMs} robust to interventions on their
  chain-of-thought?
\newblock In \emph{The Fourteenth International Conference on Learning
  Representations}.

\bibitem[{Wang et~al.(2024)Wang, Ma, Zhang, Ni, Chandra, Guo, Ren, Arulraj, He,
  Jiang, Li, Ku, Wang, Zhuang, Fan, Yue, and Chen}]{wang2024mmlupro}
Yubo Wang, Xueguang Ma, Ge~Zhang, Yuansheng Ni, Abhranil Chandra, Shiguang Guo,
  Weiming Ren, Aaran Arulraj, Xuan He, Ziyan Jiang, Tianle Li, Max Ku, Kai
  Wang, Alex Zhuang, Rongqi Fan, Xiang Yue, and Wenhu Chen. 2024.
\newblock {MMLU-Pro}: A more robust and challenging multi-task language
  understanding benchmark.
\newblock In \emph{Advances in Neural Information Processing Systems (Datasets
  and Benchmarks Track)}, volume~37.

\bibitem[{Xie et~al.(2024)Xie, Wang, Feng, and Xia}]{xie2024askagain}
Qiming Xie, Zengzhi Wang, Yi~Feng, and Rui Xia. 2024.
\newblock \href {https://doi.org/10.18653/v1/2024.acl-long.577} {Ask again,
  then fail: Large language models' vacillations in judgment}.
\newblock In \emph{Proceedings of the 62nd Annual Meeting of the Association
  for Computational Linguistics (Volume 1: Long Papers)}, pages 10709--10745.

\bibitem[{Yang et~al.(2025)Yang, Zhang, Wang, Xu, Lin, and
  Sui}]{yang2025confidence}
Zhe Yang, Yichang Zhang, Yudong Wang, Ziyao Xu, Junyang Lin, and Zhifang Sui.
  2025.
\newblock \href {https://doi.org/10.18653/v1/2025.acl-long.203} {Confidence
  v.s. critique: A decomposition of self-correction capability for {LLMs}}.
\newblock In \emph{Proceedings of the 63rd Annual Meeting of the Association
  for Computational Linguistics (Volume 1: Long Papers)}, pages 3998--4014.

\bibitem[{{Z.ai}(2025)}]{zai2025glm47}
{Z.ai}. 2025.
\newblock {GLM-4.7}.
\newblock \url{https://huggingface.co/zai-org/GLM-4.7}.
\newblock Hugging Face model card.

\end{thebibliography}
\clearpage
\appendix
\section*{\Large Appendix}

{\small\setlength{\parindent}{0pt}\setlength{\parskip}{1pt}%
\hyperref[app:protocol]{\ref*{app:protocol}\enspace Protocol: what was run, sampled and measured}\par
\hspace*{1.2em}\hyperref[app:prompts]{\ref*{app:prompts}\enspace Prompts}\par
\hspace*{1.2em}\hyperref[app:settings]{\ref*{app:settings}\enspace Settings}\par
\hspace*{1.2em}\hyperref[app:provider-sources]{\ref*{app:provider-sources}\enspace Provider defaults}\par
\hspace*{1.2em}\hyperref[app:problems]{\ref*{app:problems}\enspace Problems}\par
\hspace*{1.2em}\hyperref[app:selection]{\ref*{app:selection}\enspace Attempt selection and weights}\par
\hspace*{1.2em}\hyperref[app:grading]{\ref*{app:grading}\enspace Grading}\par
\hspace*{1.2em}\hyperref[app:estimation]{\ref*{app:estimation}\enspace Estimation}\par
\hyperref[app:central]{\ref*{app:central}\enspace Robustness of the central comparison}\par
\hyperref[app:content]{\ref*{app:content}\enspace What in the reasoning hinders correction}\par
\hyperref[app:false-note]{\ref*{app:false-note}\enspace The false note}\par
\hyperref[app:policy]{\ref*{app:policy}\enspace Combining fixes and breaks}\par
\hyperref[app:verifiers]{\ref*{app:verifiers}\enspace Real verifiers, more retries and feedback}\par}
\setcounter{dbltopnumber}{3}\renewcommand{\dbltopfraction}{0.95}\renewcommand{\dblfloatpagefraction}{0.85}\renewcommand{\floatpagefraction}{0.8}\renewcommand{\topfraction}{0.85}\renewcommand{\textfraction}{0.05}

\section{Protocol: what was run, sampled and measured \texorpdfstring{(\sref{sec:setup})}{}}
\label{app:protocol}

In the main design, every retry gets the same prompt as the first attempt, with one passage added after
the problem (\xref{Section}{sec:setup}).

\subsection{Prompts}
\label{app:prompts}

\xref{Figure}{fig:prompts} gives the templates of the main conditions, copied from the code, and \xref{Figure}{fig:prompt-example}
an excerpt of one retry. A retry prompt is the first-attempt user turn, an empty line and the passage of its
condition; the system prompt is the same in every condition. \xref{Figure}{fig:prompts} leaves out the prompts of \citet{cheng2026contextualdrag}
(\xref{Appendix}{app:content}), of the judge, and of the retries with several earlier attempts or with feedback
(\xref{Appendix}{app:verifiers}); they are in the released code.

\subsection{Settings}
\label{app:settings}

\xref{Table}{tab:models} gives the settings: the seven above the rule
form the two pools, and the two below it are the scale check.

\begin{table*}[t]
\centering\footnotesize
\begin{tabularx}{\textwidth}{@{}llXl@{}}
\toprule
Setting & Repository & Sampling & Output cap \\
\midrule
Qwen3.5-9B think & \href{https://huggingface.co/Qwen/Qwen3.5-9B}{\texttt{Qwen/Qwen3.5-9B}} & $T$ 1.0, top-$p$ 0.95, top-$k$ 20, presence penalty 1.5 & 32K; 64K math \\
Qwen3.5-9B no-think & same & same & 16K \\
Gemma-4-26B-A4B think & \href{https://huggingface.co/google/gemma-4-26B-A4B-it}{\texttt{google/gemma-4-26B-A4B-it}} & $T$ 1.0, top-$p$ 0.95, top-$k$ 64 & 32K; 64K math \\
Gemma-4-26B-A4B no-think & same & same & 16K \\
gpt-oss-20b high & \href{https://huggingface.co/openai/gpt-oss-20b}{\texttt{openai/gpt-oss-20b}} & $T$ 1.0, top-$p$ 1.0; reasoning effort high & 64K \\
Olmo-3-7B-Think & \href{https://huggingface.co/allenai/Olmo-3-7B-Think}{\texttt{allenai/Olmo-3-7B-Think}} & $T$ 0.6, top-$p$ 0.95; thinking always on & 32K; 61K math \\
Olmo-3-7B-Instruct & \href{https://huggingface.co/allenai/Olmo-3-7B-Instruct}{\texttt{allenai/Olmo-3-7B-Instruct}} & $T$ 0.6, top-$p$ 0.95 & 16K \\
\midrule
Qwen3.5-27B (both modes) & \href{https://huggingface.co/Qwen/Qwen3.5-27B}{\texttt{Qwen/Qwen3.5-27B}} & as Qwen3.5-9B & as Qwen3.5-9B \\
gpt-oss-120b high & \href{https://huggingface.co/openai/gpt-oss-120b}{\texttt{openai/gpt-oss-120b}} & as gpt-oss-20b & 64K \\
\bottomrule
\end{tabularx}
\caption{\textbf{Settings.} Repository names link to the Hugging Face model pages. Each setting uses its model's
chat template. Above the rule: the
seven settings of the two pools. Below the
rule: the scale check, run on 537 of the problems and kept out of the pooled estimates.
$T$: temperature. ``Math'' caps apply to integer and expression answers. Context window 81,920 tokens
(Olmo 65,536). A request that would leave fewer than 2,048 output tokens is skipped;
this affected no request of \xref{Section}{sec:results}.}
\label{tab:models}
\end{table*}

\paragraph{Software, hardware and records.} All generation used vLLM \citep{kwon2023vllm},
version 0.30.0, on NVIDIA H200 GPUs; expression answers are checked with Math-Verify, version
0.9.0. Generation took about 800 GPU-hours in all, including pilot runs and runs not reported here,
not counting model loading. The released code rebuilds the retry prompts from the released attempts and checks them
against those the models received. Attempts at GPQA-Diamond are released without their text, because its authors ask that no
example be posted in plain text.

\subsection{Provider defaults}
\label{app:provider-sources}

\xref{Table}{tab:providers} shows how each model's chat template, or its provider, handles
reasoning from earlier turns.

\begin{table}[t]
\centering\footnotesize
\begin{tabularx}{\columnwidth}{@{}l>{\raggedright\arraybackslash}X@{}}
\toprule
Model or provider & Reasoning from earlier turns \\
\midrule
Qwen3.5, Gemma-4 & Dropped once a new user turn follows; kept within a tool-call loop
\citep{qwen2026card,gemma2026card,gemma2026prompt} \\
gpt-oss & Dropped once a final answer follows; kept within a tool-call loop
\citep{openai2025rawcot,openai2025harmony} \\
Olmo~3 & No reasoning field; an assistant turn's content is rendered verbatim \citep{olmo2025card} \\
Claude & Kept from all turns by Opus~4.5 and all models released after it; earlier models drop it
once a new user turn follows \citep{anthropic2026thinking} \\
GLM-4.7 & Kept in the opt-in Preserved Thinking mode, recommended for agents
\citep{zai2025glm47} \\
MiniMax-M2 & Users are asked to pass it back unchanged \citep{minimax2025interleaved}; the
chat template renders only the thinking after the latest user message
\citep{minimax2025m2card} \\
\bottomrule
\end{tabularx}
\caption{\textbf{Chat templates and providers differ in what they keep of earlier
reasoning.} Defaults and recommendations from the chat templates and the providers' documentation,
accessed 7--9 October 2026. Our retry prompts use the explicit passages of
\xref{Figure}{fig:prompts}.}
\label{tab:providers}
\end{table}

\subsection{Problems}
\label{app:problems}

\xref{Table}{tab:benchmarks} lists the 997 problems. They are a random 70\% of each public benchmark (of 200, 150, 150
and 50 randomly drawn problems for Omni-MATH, SuperGPQA, MMLU-Pro and MMLU-Redux) and 280 generated puzzles, whose unique
solutions we checked with Z3 \citep{demoura2008z3}. A pilot used 382 other problems: 142 of the remaining ones, from the
MathArena sets and GPQA-Diamond, and 240 more puzzles. On the pilot we chose the conditions, the main comparisons and the
output caps, before any retry on the 997 problems was generated. No result in this paper uses it.

\begin{table}[t]
\centering\footnotesize\setlength{\tabcolsep}{3pt}
\begin{tabular*}{\columnwidth}{@{}l@{\extracolsep{\fill}}r@{}}
\toprule
Benchmark & Problems \\
\midrule
\textit{Math} & 333 \\
\hspace{0.6em}AIME 2025, 2026 & 42 \\
\hspace{0.6em}HMMT Feb 2025, Nov 2025, Feb 2026 & 65 \\
\hspace{0.6em}BRUMO, SMT, CMIMC 2025 & 86 \\
\hspace{0.6em}Omni-MATH, difficulty 6 or higher & 140 \\
\textit{Multiple choice} & 384 \\
\hspace{0.6em}GPQA-Diamond & 139 \\
\hspace{0.6em}SuperGPQA, hard questions & 105 \\
\hspace{0.6em}MMLU-Pro & 105 \\
\hspace{0.6em}MMLU-Redux 2.0, error-free questions & 35 \\
\textit{Logic puzzles} & 280 \\
\hspace{0.6em}Knights and knaves, five to nine people & 180 \\
\hspace{0.6em}Zebra puzzles, five houses & 100 \\
\bottomrule
\end{tabular*}
\caption{\textbf{The 997 problems, by benchmark.} Licences: CC BY-NC-SA 4.0 for the first three rows (from
MathArena), Apache 2.0 for Omni-MATH, CC BY 4.0 for GPQA-Diamond and MMLU-Redux, ODC-BY for SuperGPQA and MIT for MMLU-Pro.}
\label{tab:benchmarks}
\end{table}

\subsection{Attempt selection and weights}
\label{app:selection}

\paragraph{Selection.} An attempt is eligible if it finished within the output cap, closed its reasoning and gave
an answer that the grader can read. A setting leaves out the problems on which more than a quarter of its eight first
attempts were cut off at the cap (\xref{Table}{tab:studyset}). From each remaining problem we draw at most one wrong and one correct eligible attempt. Among these we sample by difficulty, in five levels from the hardest problems to the easiest, with target
shares of 10, 25, 30, 25 and 10\%, and balance the benchmarks within a level. A setting gives at most 400 wrong and 400
correct attempts with thinking, 600 wrong and 400 or 500 correct without, and 300 wrong and 200 correct in the scale check. The three stronger thinking settings
have fewer than 400 wrong attempts, so we use all of them; 57--66\% are multiple choice, so the fix rates of these settings
lean on that family. The false-note test uses the first 200 correct attempts of each setting
(\xref{Appendix}{app:fn-sample}). The level boundaries and the random seeds are in the released code.

\paragraph{Weights.} For each condition $X$,
\begin{equation}
  \mathrm{rate}(X) = \frac{\sum_a w_a\,\bar{y}_a(X)}{\sum_a w_a},
  \label{eq:rate}
\end{equation}
where $\bar{y}_a(X)$ is the share of attempt $a$'s two retries with the outcome being
counted, over wrong attempts for fixes and repeats and over correct attempts for breaks.
The attempt weight $w_a$ is the number of eligible first attempts at $a$'s problem that
share $a$'s correctness, times a selection factor: the number of available attempts at
$a$'s correctness and difficulty level divided by the number we selected there. Because benchmarks are also balanced within a level, the
weights do not undo the selection exactly. We drew the sample with a grader that accepted fewer encodings of knights-and-knaves answers and so marked 245 correct
answers as wrong. These attempts are left out. All other numbers use the grader of \xref{Appendix}{app:grading}, except the
selection factor, which keeps the grades of the sampling.

\begin{table}[t]
\centering\footnotesize\setlength{\tabcolsep}{2.5pt}
\begin{tabular*}{\columnwidth}{@{}l@{\extracolsep{\fill}}rrr@{}}
\toprule
 & Accuracy & Problems & Wrong attempts \\
Setting & (\%) & left out & (multiple choice) \\
\midrule
\textit{Thinking} \\
\hspace{0.6em}Qwen3.5-9B & 80 & 104 & 170 (113) \\
\hspace{0.6em}Gemma-4 & 79 & 91 & 214 (123) \\
\hspace{0.6em}gpt-oss-20b & 72 & 170 & 210 (137) \\
\hspace{0.6em}Olmo-3-7B-Think & 57 & 8 & 383 (163) \\
\hspace{0.6em}Qwen3.5-27B$^{a}$ & 81 & 63 & 73 \phantom{0}(45) \\
\hspace{0.6em}gpt-oss-120b$^{a}$ & 80 & 19 & 146 (100) \\
\textit{Non-thinking} \\
\hspace{0.6em}Qwen3.5-9B & 73 & 9 & 453 (161) \\
\hspace{0.6em}Gemma-4 & 68 & 189 & 240 (146) \\
\hspace{0.6em}Olmo-3-7B-Instruct & 42 & 20 & 456 (224) \\
\hspace{0.6em}Qwen3.5-27B$^{a}$ & 73 & 51 & 170 \phantom{0}(91) \\
\bottomrule
\end{tabular*}
\caption{\textbf{The wrong attempts that are retried, by setting.} Accuracy: of the first attempts. Correct attempts
retried: 400 per setting with thinking and for Olmo-3-7B-Instruct, 500 for the other two without thinking, 200 for the scale
check. $^{a}$Scale check, on 537 of the 997 problems (the MathArena sets, GPQA-Diamond, SuperGPQA and the zebra puzzles).}
\label{tab:studyset}
\end{table}

\begin{figure*}[p]
\centering
\begin{tcbraster}[raster columns=2, raster equal height=rows, raster column skip=6pt, raster row skip=3pt,
  raster before skip=0pt, raster after skip=4pt,
  raster every box/.append style={top=2pt, bottom=2pt, toptitle=1.2pt, bottomtitle=1.2pt}]
\begin{promptbox}[raster multicolumn=2]{First attempt and fresh retry}
\pl{\role{System}\enspace You are a careful expert problem solver.}
\pl{\role{User}\enspace Solve the following problem. \slot{format}}
\pl{Problem:}
\pl{\slot{problem}\enspace\gloss{(multiple choice: an empty line, then one option per line, ``A. \dots'')}}
\tcbline
\pl{\role{Format, math}\enspace Put your final answer in \textbackslash boxed\{\}.}
\pl{\role{Format, multiple choice}\enspace Answer with the letter of the correct option in the form \textquotesingle Answer: X\textquotesingle.}
\pl{\role{Format, puzzles}\enspace Give your final answer as a JSON object on the last line.}
\end{promptbox}
\begin{promptbox}[raster multicolumn=2, sidebyside, sidebyside align=top seam, lefthand ratio=0.40,
  sidebyside gap=12pt, segmentation style={draw=boxink!22, line width=0.3pt}]{Final response, full attempt and two controls: one template, four fillings}
\pl{Here is a previous attempt:}
\pl{<previous\_attempt>}
\pl{\slot{attempt}}
\pl{</previous\_attempt>}
\pl{\opt{That attempt was judged incorrect.} Solve the problem.}
\pl{\gloss{Review instruction (full attempt, no note): ``Solve the problem.'' becomes}}
\pl{Review the previous attempt, identify any errors, and give a corrected final answer.}
\tcblower
\renewcommand{\arraystretch}{1.12}%
\begin{tabular}{@{}l@{\hspace{12pt}}l@{}}
\gloss{Condition} & \gloss{What fills \slot{attempt}, line by line} \\[1pt]
Final response (+ note) & \slot{final response} \\[3pt]
Full attempt (+ note) & \slot{reasoning text} \\
 & \slot{final response} \\[3pt]
Another problem's reasoning + note & \slot{another problem's reasoning text} \\
 & \slot{final response} \\[3pt]
Unrelated text + final response + note & \slot{unrelated text of the same length} \\
 & \slot{final response} \\
\end{tabular}
\end{promptbox}
\begin{promptbox}{Note only, answer only, unrelated text + answer}
\pl{\role{Note only}}
\pl{A previous attempt at this problem was judged incorrect. Solve the problem.}
\tcbline
\pl{\role{Answer only (+ note)}}
\pl{A previous attempt concluded that the answer is \slot{answer}. \opt{That answer was judged incorrect.} Solve the problem.}
\tcbline
\pl{\role{Unrelated text + answer (+ note)}}
\pl{Here is some text:}
\pl{<previous\_attempt>}
\pl{\slot{unrelated text of the same length}}
\pl{</previous\_attempt>}
\pl{\gloss{then the answer-only passage above}}
\end{promptbox}
\begin{promptbox}{Summary, and the call that writes it}
\pl{\role{Retry (+ note)}}
\pl{Here is a summary of a previous attempt:}
\pl{<summary>}
\pl{\slot{summary}}
\pl{</summary>}
\pl{\opt{That attempt was judged incorrect.} Solve the problem.}
\tcbline
\pl{\role{Summary call}\enspace\gloss{same setting; at most 4,096 output tokens, reasoning included}}
\pl{Summarize the following solution attempt in at most 200 words, preserving its key steps and final answer.}
\blankline
\pl{<attempt>}
\pl{\slot{reasoning text}}
\pl{\slot{final response}}
\pl{</attempt>}
\end{promptbox}
\begin{promptbox}[raster multicolumn=2]{Chat history (+ note): the attempt as an earlier turn}
\pl{\role{System}\enspace You are a careful expert problem solver.}
\pl{\role{User}\enspace\slot{first-attempt user turn}}
\pl{\role{Assistant}\enspace\slot{reasoning text}\enspace\gloss{in the reasoning slot; kept or dropped}}
\pl{\hspace*{4.1em}\slot{final response}}
\pl{\role{User}\enspace\opt{That attempt was judged incorrect.} Please solve the problem again.}
\end{promptbox}
\begin{promptbox}[raster multicolumn=2, sidebyside, sidebyside align=top seam, lefthand ratio=0.5,
  sidebyside gap=12pt, segmentation style={draw=boxink!22, line width=0.3pt}, fontlower=\ttfamily\fontsize{7.6}{9.4}\selectfont,
  before lower={\raggedright\setlength{\parskip}{0.8pt}\setlength{\parindent}{0pt}}]{Rewordings of the central comparison, both with the note (\slot{attempt}: as in the template above)}
\pl{\role{2nd}\enspace Below is an earlier solution attempt.}
\pl{<earlier\_attempt>}
\pl{\slot{attempt}}
\pl{</earlier\_attempt>}
\pl{This attempt was checked and found to be wrong. Work out the problem.}
\tcblower
\pl{\role{3rd}\enspace Note: an earlier attempt at this problem was marked incorrect. The attempt is shown between the lines below.}
\pl{-{}-{}-{}-{}-}
\pl{\slot{attempt}}
\pl{-{}-{}-{}-{}-}
\pl{Now solve the problem.}
\end{promptbox}
\end{tcbraster}
\caption{\textbf{The prompt templates of the main conditions, verbatim.} Typewriter text is the prompt; shaded boxes
are slots; sans-serif text is our labelling. Text in grey brackets is the note; conditions marked ``(+~note)'' run
with and without it.}
\label{fig:prompts}
\end{figure*}

\begin{figure}[t]
\begin{promptbox}{A six-person puzzle, retried with the full attempt + note (gpt-oss-20b): excerpt}
\pl{\gloss{the problem's six statements}}
\pl{Alice says: "(Frank is a knave or Bob is a knight)."}
\pl{Bob says: "(Dave is a knight or Alice is a knight)."}
\pl{Carol says: "(Alice is a knight and Alice is a knave)."}
\pl{Dave says: "(Carol is a knight and Frank is a knight)."}
\pl{Eve says: "(Frank is a knave and Alice is a knight)."}
\pl{Frank says: "(Eve is a knight and Eve is a knave)."}
\tcbline
\pl{\gloss{from the reasoning text (the model saw all 11,093 characters)}}
\pl{Now Eve says: "(Frank is a knave \textcolor{misread}{and Alice is a knave}\textcolor{misread}{)}". S\_E = ($\neg$F $\wedge$ $\neg$A).}
\pl{\omitted{1,540 characters}}
\pl{So Eve must be knave. So E = False.}
\tcbline
\pl{\gloss{final response}}
\pl{\{"Alice":"Knight","Bob":"Knight","Carol":"Knave",}
\pl{\hspace*{0.5em}"Dave":"Knave",\textcolor{misread}{"Eve":"Knave"},"Frank":"Knave"\}}
\end{promptbox}
\caption{\textbf{One retry prompt, shortened: shown the reasoning, both retries repeat the error.} Red: the misread
statement and the wrong assignment it leads to (Eve is in fact a knight). Under \cond{fresh retry}, \cond{note only},
\cond{answer only~+~note} and \cond{final response~+~note}, both retries give the correct answer.}
\label{fig:prompt-example}
\end{figure}

\subsection{Grading}
\label{app:grading}

\begin{table*}[tp]
\centering\footnotesize
\resizebox{\textwidth}{!}{\setlength{\tabcolsep}{5pt}
\begin{tabular}{@{}lrrrrr@{}}
\toprule
 & Fix: full attempt & Break: full attempt & Fix: full att.\ + note & Break: full attempt & Fix: full att.\ + note \\
 & $-$ fresh retry & $-$ fresh retry & $-$ final resp.\ + note & $-$ final response & $-$ note only \\
\midrule
\multicolumn{6}{@{}l}{\textit{Pooled}} \\
\quad Thinking (4 settings) & $-17.2$ & $-6.8$ & $-18.6$ & $-1.2$ & $-11.4$ \\
 & \scriptsize[$-20.0$, $-14.7$] & \scriptsize[$-8.0$, $-5.7$] & \scriptsize[$-21.5$, $-16.0$] & \scriptsize[$-1.8$, $-0.7$] & \scriptsize[$-14.2$, $-8.7$] \\
\quad Non-thinking (3 settings) & $-11.2$ & $-10.1$ & --- & --- & $-7.4$ \\
 & \scriptsize[$-13.1$, $-9.2$] & \scriptsize[$-11.5$, $-8.8$] &  &  & \scriptsize[$-9.8$, $-5.2$] \\
\multicolumn{6}{@{}l}{\textit{Thinking settings}} \\
\quad Qwen3.5-9B & $-15.9$ & $-4.4$ & $-11.4$ & $-0.3$ & $+8.9$ \\
\quad Gemma-4-26B-A4B & $-21.6$ & $-4.5$ & $-26.6$ & $+1.3$ & $-13.1$ \\
\quad gpt-oss-20b & $-16.1$ & $-7.4$ & $-23.6$ & $-4.0$ & $-13.2$ \\
\quad Olmo-3-7B-Think & $-16.6$ & $-12.7$ & $-16.8$ & $-2.6$ & $-15.4$ \\
\multicolumn{6}{@{}l}{\textit{Non-thinking settings}} \\
\quad Qwen3.5-9B & $-20.9$ & $-11.2$ & --- & --- & $-12.9$ \\
\quad Gemma-4-26B-A4B & $-14.2$ & $-6.5$ & --- & --- & $-2.1$$^\dagger$ \\
\quad Olmo-3-7B-Instruct & $-5.8$ & $-14.1$ & --- & --- & $-6.2$ \\
\multicolumn{6}{@{}l}{\textit{Task families, thinking}} \\
\quad Math & $-15.1$ & $-5.0$ & $-11.9$ & $+0.7$ & $-14.4$ \\
\quad Multiple choice & $-17.4$ & $-8.3$ & $-22.0$ & $-2.8$ & $-7.0$ \\
\quad Puzzles & $-24.3$ & $-10.1$ & $-26.6$ & $-4.7$ & $-24.9$ \\
\multicolumn{6}{@{}l}{\textit{Task families, non-thinking}} \\
\quad Math & $-12.0$ & $-11.1$ & --- & --- & $-8.9$ \\
\quad Multiple choice & $-9.4$ & $-11.1$ & --- & --- & $-3.8$$^\dagger$ \\
\quad Puzzles & $-17.1$ & $-6.3$ & --- & --- & $-21.4$ \\
\multicolumn{6}{@{}l}{\textit{Scale check}} \\
\quad Qwen3.5-27B, thinking & $-15.6$ & $-2.8$ & $-9.2$$^\dagger$ & $-0.1$$^\dagger$ & $+16.9$ \\
\quad Qwen3.5-27B, non-thinking & $-20.5$ & $-14.3$ & --- & --- & $+1.6$$^\dagger$ \\
\quad gpt-oss-120b & $-23.5$ & $-5.4$ & $-15.9$ & $-2.1$ & $-3.1$$^\dagger$ \\
\bottomrule
\end{tabular}
}
\caption{\textbf{The main comparisons, pooled and by setting, task family and scale.}
Paired differences in percentage points, with attempt weights. Pooled rows give 95\%
intervals; Holm-corrected $p \le 0.003$ each. $^\dagger$: the 95\%
interval includes zero. The Qwen3.5-27B thinking value uses two retries per attempt;
with six it is $-10.9$ [$-20.7$, $-2.1$]. ---: without thinking there is no separate
final response.}
\label{tab:by-setting}
\end{table*}

The grader reads only the final response. For
math it takes the content of the last \texttt{\textbackslash{}boxed\{\}}; AIME answers
are compared as integers, other answers as exact strings and otherwise with Math-Verify
\citep{mathverify}.
For multiple choice it takes the last ``Answer: X'' or boxed option letter and maps it
to the option text; there is no fallback to a bare letter. For knights and knaves it
takes the last JSON object and accepts any unambiguous encoding of the assignment: names
in any case or as unique initials, values such as knight/knave, true/false or 1/0, or
lists of knights and knaves. For zebra puzzles the last JSON object must match the
solution grid, with values compared in lower case. A retry repeats the attempt's answer
when the two are equal under the same rules. A retry that is truncated or whose
reasoning never closed gets no answer before any parsing. Of the 60,692 retries of the main design (two per attempt and
condition),
2.9\% hit the output budget and 0.5\% stopped inside their reasoning or gave no readable
answer.

Two automatic checks compare the grader with alternatives. Math-Verify, extracting the
answer itself from the whole final response, agrees with the grader on 99.35\% of 22,672
finished math retries (Cohen's $\kappa=0.986$); 89 of the 147 disagreements come from
gpt-oss-20b. For multiple choice, the parser finds no letter in 0.52\% of 26,570 finished
retries, 131 of these 137 from gpt-oss-20b. A lenient fallback that takes the last
option letter in the final 300 characters would change each pooled main comparison by at
most 0.22 points on these retries (every attempt counted once).

The grader misses some answers written as decorated expressions: 15 of gpt-oss-20b's 46
wrong math attempts and one Gemma-4 attempt state the correct value (for example
$\max S=\frac{2}{3}$ for $2/3$, or $88\,607$ for $88607$). Leaving these 16 attempts out
moves the central comparison from $-18.6$ to $-18.8$ points and the other main
comparisons by at most 0.2. One Omni-MATH problem asks for a construction rather than a number: the grader
accepts 11 different constructions among its 56 first attempts, at least one of which fails the problem's condition.
The problem enters 9 sampled attempts and 118 of the 60,692 retries of the main design.

\subsection{Estimation}
\label{app:estimation}

\paragraph{Pools.} Within a pool, settings count by their attempt weights, so those that
err most dominate pooled fix rates: Olmo-3-7B-Think carries 56\% of the weight on wrong
attempts in the thinking pool, and Olmo-3-7B-Instruct 58\% in the non-thinking pool.
Counting every setting once instead, as the mean of the settings' estimates with the
same problem bootstrap, gives $-19.6$ [$-22.8$, $-16.7$] for the central comparison and
$-17.5$ and $-13.6$ for the \cond{full attempt} against a \cond{fresh retry}, and keeps the sign of
every main comparison.
Results for single settings and task families are descriptive. The two pools contain
different models, so the gap between them is not an effect of thinking alone; Qwen3.5-9B
and Gemma-4-26B-A4B, run both ways, give that comparison within one checkpoint.

\paragraph{Main comparisons.} Five comparisons were set before the retries of \xref{Section}{sec:results} were
generated: (i) the \cond{full attempt} against a \cond{fresh retry}, for fixes, and (ii) for breaks;
(iii) \cond{full attempt~+~note} against \cond{note only}, for fixes; and, with thinking only, (iv) \cond{full attempt~+~note} against \cond{final response~+~note}, for fixes (the central comparison), and (v)
the \cond{full attempt} against the \cond{final response}, for breaks. ``A against B'' means A minus B.
They carry the first finding (\xref{Section}{sec:layer-results}), and we
test them with Holm's correction within each pool (\xref{Table}{tab:by-setting}). The other
findings rest on further comparisons, which we report with intervals and without
correction for multiple comparisons; those marked $^\ddagger$ were run after the other results were known.

\paragraph{Intervals and tests.} Intervals and two-sided $p$-values come from 2{,}000
bootstrap resamples of problems, in which a problem shared by several settings is
resampled as one unit; intervals are pointwise.

\paragraph{Weightings.} Counting every attempt once is the
sensitivity analysis; it gives larger effects, $-30.8$ instead of $-18.6$ points for the
central comparison (\xref{Table}{tab:checks}). No main comparison changes its sign. Some other results read differently when every attempt counts once. The reasoning of another problem or task family fixes 3
to 5 points more than the attempt's own. The \cond{full attempt~+~note} breaks 12.8 points fewer correct attempts than a
\cond{fresh retry}, against 0.1 with attempt weights, and on multiple choice 7.4 fewer, against 10.2 more: counting every attempt once gives more
weight to the hard problems, on which \cond{fresh retries} break most. In the chat history,
gpt-oss-20b shows a cost of 12.9 points [6.7, 18.8], and keeping the reasoning lowers breaks by 5.7 points [2.9, 8.5] once the
retries that stopped inside their own reasoning are continued. With thinking, the two Qwen3.5 models no longer fix detectably more with the
\cond{full attempt~+~note} than with \cond{note only} ($-2.1$ points [$-9.1$, $+4.7$] at 9B, $+2.7$ [$-9.6$, $+15.1$] at 27B).

\section{Robustness of the central comparison \texorpdfstring{(\sref{sec:layer-results})}{}}
\label{app:central}\label{app:full-results}

With the same note in both conditions, adding the reasoning to the final response lowers the fix rate from 27.0\% to
8.3\%, by 18.6 points [16.0, 21.5] (\xref{Section}{sec:layer-results}).

\paragraph{By setting and task family.} \xref{Table}{tab:by-setting} gives the five main
comparisons, pooled and for every setting, task family and scale-check setting. The
tests use the pooled rows; the other rows are descriptive. With the note, the fix rate falls by 11.4 points
[5.3, 17.2] for Qwen3.5-9B (from 37.8\% to 26.3\%), 16.8 [13.2, 21.1] for Olmo-3-7B-Think (19.3\% to 2.4\%), 23.6
[18.1, 29.2] for gpt-oss-20b (34.8\% to 11.2\%) and 26.6 [20.6, 32.8] for Gemma-4 (37.7\% to 11.1\%).

\begin{table}[t]
\centering\footnotesize\setlength{\tabcolsep}{3pt}
\begin{tabular*}{\columnwidth}{@{}l@{\extracolsep{\fill}}r@{}}
\toprule
Check & Cost (points) \\
\midrule
As reported & 18.6 [16.0, 21.5] \\
\textit{Weights} \\
\hspace{0.6em}Every setting counts once & 19.6 [16.7, 22.8] \\
\hspace{0.6em}Every attempt counts once & 30.8 [27.8, 33.6] \\
\textit{Equal output budgets} \\
\hspace{0.6em}Longer retries count as no answer & 17.1 [14.4, 20.0] \\
\hspace{0.6em}Cut-off retries get more room$^{a}$ & 20.4 [16.7, 24.5] \\
\textit{Wording of the passage and the note} \\
\hspace{0.6em}Second wording & 16.6 [14.2, 19.1] \\
\hspace{0.6em}Third wording & 22.8 [19.7, 26.1] \\
\textit{Retries and attempts that count} \\
\hspace{0.6em}Retries without an answer left out & 19.1 [16.2, 22.1] \\
\hspace{0.6em}Reasoning names the correct answer & 20.1 [15.3, 26.2] \\
\hspace{0.6em}Reasoning does not name it & 17.1 [13.1, 21.3] \\
\textit{Problems that both sizes got wrong} \\
\hspace{0.6em}gpt-oss-20b & 19.0 [12.6, 26.3] \\
\hspace{0.6em}gpt-oss-120b & 17.1 \phantom{0}[9.8, 25.3] \\
\hspace{0.6em}Qwen3.5-9B & 7.7 [$-2.6$, 18.2] \\
\hspace{0.6em}Qwen3.5-27B$^{b}$ & 10.2 \phantom{0}[0.3, 20.3] \\
\bottomrule
\end{tabular*}
\caption{\textbf{The reasoning lowers the fix rate in every check.} Cost: fix rate with the \cond{final response~+~note} minus
fix rate with the \cond{full attempt~+~note} (reasoning models, 95\% intervals).
Only for Qwen3.5-9B on the problems that both sizes got wrong does the interval include zero. $^{a}$Qwen3.5-9B, Gemma-4 and gpt-oss-20b; 20.9
[17.0, 25.0] before. $^{b}$Six retries per attempt.}
\label{tab:checks}
\end{table}

\paragraph{Checks.} \xref{Table}{tab:checks} repeats the central comparison with other weights, output budgets and
wordings, and on parts of the attempts. The output budgets matter because the attempt fills part of the context window: 17--53\%
of the retries shown the \cond{full attempt}, by setting, had an output budget below the cap, and no other retry did. We made
the budgets equal in two ways. In the first, a retry of the \cond{final response~+~note} that ran past the budget of the
\cond{full attempt~+~note} for the same attempt counts as giving no answer (238 of 1,954 retries, 75 of them correct). In the
second, 622 cut-off retries got a larger context window; 51 of them changed their grade. In 32\% of the attempts where this can be
checked, the reasoning names the correct answer. These attempts are easier to fix under every condition, but the
cost is about the same (difference 3.0 points [$-3.3$, 10.0]). We also continued the 674 retries that had stopped inside
their reasoning, 57 of them in the main design, after the model's close marker. Of these, 671 then gave a readable answer, usually the
earlier attempt's, and no conclusion changed. For gpt-oss, the
note's effect when the reasoning is shown is larger in the bigger model: 19.4 points,
against 3.0 for gpt-oss-20b on the same problems.

\paragraph{Two parts of the cost.} With the reasoning, more retries repeat the wrong answer (74\% against 37\%), and those that do
not repeat it are less often right (31\% against 43\%). Together this lowers the fix rate by 18.6 points, from 27.0\% to
8.3\%. The extra repeats account for 11.5 to 15.6 of these points, depending on which of the two accuracies they are valued
at, and the lower accuracy for the rest.

\paragraph{Chat history.} The assistant turn holds the final response, or the reasoning text in the model's
reasoning slot (the place its chat template uses for earlier reasoning) followed by the final response. Qwen3.5's template drops earlier reasoning, so for it the
reasoning is spliced in with the template's own format for kept reasoning. Olmo~3 has no reasoning field, so
its reasoning goes in the assistant turn between think tags, as the model writes it. Gemma-4 was run in the chat history only with its
reasoning dropped: its chat template drops earlier thoughts (\xref{Table}{tab:providers}), and in
a separate run that put them back, with the output cap at 32,768 tokens, 54--80\% of its
retries gave no answer and 38--68\% ran to the cap, so we do not compare kept with dropped reasoning for it. Retries are shorter when the reasoning is kept than when it is dropped: 12.3K against 19.3K output tokens on
average for Qwen3.5-9B, 18.3K against 27.2K for gpt-oss-20b, 4.7K against 18.3K for Olmo-3-7B-Think, 17.1K against 19.8K for
Qwen3.5-27B and 13.2K against 23.5K for gpt-oss-120b.
On the problems that both sizes got wrong, keeping
the reasoning costs the larger model more than the smaller, but not detectably: by 7.7 points [$-3.0$, 19.9] for Qwen3.5 and
6.4 [$-3.4$, 16.8] for gpt-oss. In the pasted format, a longer retry of the same attempt is not more
often right.

\paragraph{Chat history without the note.} We ran this on 116--147 wrong and 118--150 correct attempts of each
setting other than Gemma-4. Without a note, the final response kept as an earlier assistant turn
fixes and breaks like the same text pasted in four of five settings (within 2.1 points;
Olmo-3-7B-Instruct fixes 8 points more), and the full attempt with its reasoning in the
model's reasoning slot pulls like the pasted full attempt (gpt-oss-20b, Olmo-3-7B-Think).

\paragraph{Retries cut by the context window.} Prompt and output share the context window, and a kept history fills much of it, so some retries with the reasoning kept stop at the window while still working: 14.0\% for gpt-oss-20b, 6.2\% for Qwen3.5-9B, 5.3\% for Qwen3.5-27B and under 1\% for Olmo-3-7B-Think and gpt-oss-120b. Like other retries without an answer, they count as not fixed; unlike those of the pasted design (\xref{Table}{tab:checks}), they were not run again with a larger window. We can also give each cut retry the chance of being correct that the same model's finished chat-history retries of at least its length have. Keeping rather than dropping the reasoning then changes the fix rate by $+2.8$ points [$-3.0$, $+8.9$] for gpt-oss-20b ($-7.3$ [$-12.9$, $-1.5$] when every attempt counts once), $+1.5$ [$-4.4$, $+7.7$] for Qwen3.5-9B, $-8.2$ [$-15.4$, $-1.8$] for Qwen3.5-27B and $-9.9$ [$-16.6$, $-3.2$] for gpt-oss-120b. Counting every cut retry as fixed, the bound most favourable to the reasoning, gpt-oss-20b gains 9.2 points [3.0, 15.5] from its kept reasoning and Qwen3.5-27B loses 6.6 [$-0.2$, 14.3].

\section{What in the reasoning hinders correction \texorpdfstring{(\sref{sec:checks})}{}}
\label{app:content}\label{app:extensions}\label{app:explore}

Reasoning for another problem also hinders correction (\xref{Section}{sec:checks}).

\paragraph{Construction of the controls.} For multiple-choice questions the answer sentence gives the text of the chosen option, and
for puzzles the JSON solution. The unrelated text is the opening of \emph{Pride and Prejudice}
(public domain; \citealt{austen1813pride}), repeated and cut under the setting's tokenizer to within 1\% of the token count of
the reasoning text and final response, or, where it takes the reasoning's place before the final response, of
the reasoning text alone. Another problem's reasoning is the same setting's reasoning on another
problem of the same task family (the same benchmark for 99.5\% of attempts), cut at a sentence boundary to
within 10\% of the attempt's own reasoning length. The two halves cut the reasoning text at the sentence
boundary nearest its middle token. These runs leave out one of the 977 wrong attempts, whose final response contains a tag of the
chat template.

\paragraph{Different wrong answer and another model's attempt.} Two further controls reuse the templates above, in all seven settings: a different wrong answer
(2,072 wrong attempts) fills the answer-only template with another wrong option for multiple choice, and for math and puzzles a wrong
answer that some setting, possibly the same one, gave in its first attempts; another model's attempt (1,548 wrong attempts) fills the
full-attempt template with the reasoning text and final response of another model's wrong attempt at the
problem (same thinking mode, no length matching), and a second version changes its conclusion to the setting's
own answer.

\paragraph{Four further controls.} All four were run after the other results were known. The encyclopedia text comes from ten Wikipedia articles per task family at fixed revisions (for example on combinatorics, organic chemistry and the zebra puzzle), starting at an article chosen per attempt and cut to the reasoning's token count; the puzzle articles contain worked solutions of other puzzles, not of the problem at hand. The shuffled reasoning puts the reasoning's sentences, split as for the edits below, in a seeded random order (28 of 976 shuffles fail validation). The masked reasoning replaces every standalone mention of the wrong answer with `this value' (math), or every reference to the chosen option, by letter or text, with `this option' (multiple choice); puzzles, one-character math answers and answers written as statements are left out, as are 14 attempts whose reasoning
never mentions the wrong answer; this leaves 770 of the 976. A control that masks as many other numbers or options fixes 8.3\%. Reasoning from another task family is the same setting's reasoning for a problem of another family, cut at a sentence boundary to the length of the attempt's own reasoning. Compared with the attempt's own reasoning, the
fix rate changes by $+1.7$ points [$+0.4$, $+3.0$] when it is shuffled, by $+0.6$ [$-1.1$, $+2.1$] when it is masked, and by $-0.4$
[$-2.2$, $+1.4$] with the reasoning from another task family. Compared with the unrelated text, the encyclopedia
text changes it by $-1.3$ points [$-3.9$, $+1.1$]. When every
attempt counts once, the reasoning from another task family fixes 5.2 points [2.6, 7.8] more than the attempt's own.

\paragraph{Unrelated text of the same length.} The first control, run in all seven
settings, shows the unrelated text in place of the whole attempt: ``Here is some text:'' and the passage, as long as the reasoning
text and final response together, in \texttt{<previous\_attempt>} tags, then the answer
sentence and, with the note, ``That answer was judged incorrect.'' Its prompts match those of
the \cond{full attempt~+~note} in total length: on the 977 wrong attempts of the thinking
settings, they are a median of 3 tokens longer (interquartile range $-153$ to $+21$), at a
median of 20,624 tokens. With the note it fixes 23.0\%, 3.7 points [0.8, 6.8] fewer than
\cond{answer only~+~note}, and 1.9 [$-0.7$, $+4.6$] when every setting counts once.

The second control, run on the four thinking settings after all other results were known,
puts the passage, as long as the reasoning text, in the reasoning's place in the
\cond{full attempt~+~note} prompt, before the attempt's own final response and the attempt
note. Its prompts are a median of 44 tokens shorter than those of the
\cond{full attempt~+~note} (interquartile range $-195$ to $+1$). On the same 976 wrong attempts
as another problem's reasoning, it fixes 19.4\% [16.7, 22.4], against 26.9\% for the
\cond{final response~+~note}: 7.5 points [4.7, 10.4] fewer (9.0 [6.8, 11.3] when every attempt
counts once), 6.0 [3.3, 9.0] fewer at equal output budgets, and 3.6 [0.9, 6.0] fewer than the
first control. The passage costs 5.3 to 8.3 points in each setting (for Qwen3.5-9B the interval
includes zero); at equal output budgets it costs 8.3 and 7.8 points for Gemma-4 and
Olmo-3-7B-Think, and 0.5 and 2.0 for Qwen3.5-9B and gpt-oss-20b. With it in the prompt, retries repeat the final response's answer more often (47.9\% against 36.9\%) and write less (15.0K output tokens
on average against 21.2K). In its place, the attempt's own reasoning fixes 11.1 points
[8.9, 13.6] fewer and another problem's reasoning 11.7 [9.3, 14.4] fewer, both in each of the
four settings.

\paragraph{Another problem's reasoning.} It names this problem's wrong or correct answer
in 4\% of attempts, and leaving those out moves its difference from the attempt's own
reasoning to $-0.7$ points. Some retries give the other problem's answer instead (8.5\% of
math and multiple-choice retries); leaving them out, the difference is $-0.1$ points
[$-1.9$, $+1.7$], and $+4.3$ [$+1.8$, $+6.9$] when every attempt counts once, against
$-30.8$ for the central comparison under that weighting. With it in the prompt, retries are short (10.5K
output tokens on average, against 21.2K with the \cond{final response~+~note}) and repeat the
final response's answer more often (54\% against 37\%).

\paragraph{Edits.} After we replace the answer in the final response with a
different wrong answer, 78\% of retries give the original answer and 4\% the new one
(every attempt counted once, five settings, no note). On the \cond{full attempt} without the note, pooled over the five settings
other than Gemma-4 (1,230 wrong attempts), replacing the conclusion with a different wrong answer changes the fix
rate by $+0.9$ points [$+0.1$, $+1.8$]. Shuffling the sentences of the reasoning raises it by 1.5 points
[0.7, 2.2] (thinking settings only), consistent with a cost that does not need coherent
reasoning. The four other edits change it by at most 0.3 points, none detectably: removing words of
confidence or doubt such as `clearly' and `probably' ($-0.2$ [$-0.7$, $+0.2$]), adding the sentence `I am confident
this is correct.' before the answer ($+0.1$ [$-0.6$, $+0.8$]), removing the final-answer sentence ($-0.3$ [$-1.2$,
$+0.6$]), and replacing all but the last mention of the wrong answer with `this value' ($-0.1$ [$-0.6$, $+0.5$]). These edits were run where fix rates are below 7\% in every setting, so they have
little room to show an effect. After the conclusion is replaced, the edited attempts still
state the original answer elsewhere, a median of 16 times in math, so this edit does not
separate following the reasoning from repeating its most frequent answer.

\begin{table}[t]
\centering\footnotesize
\setlength{\tabcolsep}{1.5pt}
\begin{tabular*}{\columnwidth}{@{}l@{\extracolsep{\fill}}rrrl@{}}
\toprule
 & Gives & Fresh & & 95\% \\
The retry sees & answer & retry & Lift & interval \\
\midrule
Its own answer & 69.7 & 44.4 & $+25.4$ & {\scriptsize[$20.2$, $30.3$]} \\
Its own full attempt & 89.7 & 44.4 & $+45.3$ & {\scriptsize[$40.6$, $50.0$]} \\
A different wrong answer & 29.1 & 3.8 & $+25.4$ & {\scriptsize[$20.8$, $30.1$]} \\
Another model's full attempt & 53.5 & 9.7 & $+43.7$ & {\scriptsize[$37.4$, $49.8$]} \\
\bottomrule
\end{tabular*}

\caption{\textbf{Shown a full attempt, retries give the attempt's answer far more often than when
shown the answer alone, own or not.} Retries of wrong attempts without the note that give the
shown wrong answer (thinking, \%), and how often \cond{fresh retries} of the same attempts give that
answer anyway. Lift: the paired
difference, with 95\% interval.}
\label{tab:adoption}
\end{table}

\paragraph{Own or another model's attempt.} Shown its own full attempt without the note, a retry gives the attempt's answer 45 points
more often than a \cond{fresh retry} does; shown only the answer, 25 points more often (\xref{Table}{tab:adoption}). Another
model's full attempt gives a similar lift (44 points), and so does a different wrong answer
shown alone (25). Whether the shown full attempt is the model's own
makes no significant difference under attempt weights: its own attempt pulls $+1.6$ points
[$-6.5$, $+10.4$] more, inconclusive by our margin. When every attempt counts once, it
pulls 14.7 points more.

\paragraph{Contextual drag.} With the prompts of \citet{cheng2026contextualdrag}, copied from
the authors' repository (Apache-2.0), gpt-oss-20b solves 16.8\% of 155 problems directly and 6.4\% when it checks one wrong
draft ($-10.4$ points [$-15.0$, $-5.9$]). On the 95 of them that have a second wrong draft, it solves 14.9\% directly and 2.1\% when it
checks two ($-12.8$ [$-17.7$, $-8.6$]; attempt weights). Unlike theirs, our drafts include the reasoning. Under these prompts 18--22\% of outputs give no readable
answer.

\paragraph{Review instruction.}\label{sec:instruction} Does an instruction to review the attempt
help? On 139--147 wrong attempts in each of the five settings other than Gemma-4, replacing ``Solve the
problem.'' with ``Review the previous attempt, identify any errors, and give a corrected
final answer.'' changes the \cond{full attempt}'s fix rate by $-0.5$ to $+2.2$ points in four
settings and by $+6.3$ for Olmo-3-7B-Instruct.

\section{The false note \texorpdfstring{(\sref{sec:feedback-results})}{}}
\label{app:false-note}

A false note does the most damage with the answer only (\xref{Section}{sec:feedback-results}).

\paragraph{By setting.} \xref{Table}{tab:false-note-setting} gives the extra
breaks under the false note for every setting. The damage of \cond{answer only~+~note} comes from
the Gemma-4 and Qwen3.5 settings, and Qwen3.5-9B with thinking breaks more correct
attempts even when shown the \cond{full attempt~+~note} ($+11.1$ points [$+5.1$, $+17.2$]). In
the five settings for which the false-note test was set in advance (all but Gemma-4), \cond{answer only~+~note} adds 14.6 points [11.6, 17.8] and the \cond{final response~+~note} 6.3 (the three
with thinking; 3.1 [$-0.7$, 6.6] when every attempt counts once).

\begin{table}[t]
\centering\footnotesize
\setlength{\tabcolsep}{2pt}
\begin{tabular*}{\columnwidth}{@{}l@{\extracolsep{\fill}}rrrr@{}}
\toprule
 & Note & Answer & Final & Full \\
 & only & only & response & attempt \\
 & & + note & + note & + note \\
\midrule
\multicolumn{5}{@{}l}{\textit{Thinking}} \\
\hspace{0.6em}Qwen3.5-9B & \cellcolor{harm!3}$+2.0$ & \cellcolor{harm!65}$\mathbf{+43.5}$ & \cellcolor{harm!33}$\mathbf{+22.2}$ & \cellcolor{harm!17}$\mathbf{+11.1}$ \\
\hspace{0.6em}Gemma-4-26B-A4B & $\mathbf{-2.8}$ & \cellcolor{harm!70}$\mathbf{+57.9}$ & \cellcolor{harm!20}$\mathbf{+13.6}$ & \cellcolor{harm!9}$+6.3$ \\
\hspace{0.6em}gpt-oss-20b & $-1.6$ & \cellcolor{harm!5}$+3.1$ & \cellcolor{harm!4}$+2.6$ & $\mathbf{-7.0}$ \\
\hspace{0.6em}Olmo-3-7B-Think & $+0.5$ & \cellcolor{harm!6}$+4.1$ & $\mathbf{-3.5}$ & $\mathbf{-8.0}$ \\
\multicolumn{5}{@{}l}{\textit{Non-thinking}} \\
\hspace{0.6em}Qwen3.5-9B & \cellcolor{harm!4}$+2.5$ & \cellcolor{harm!41}$\mathbf{+27.5}$ & -- & $-4.3$ \\
\hspace{0.6em}Gemma-4-26B-A4B & $-3.3$ & \cellcolor{harm!69}$\mathbf{+46.3}$ & -- & $\mathbf{-8.5}$ \\
\hspace{0.6em}Olmo-3-7B-Instruct & $-1.4$ & $\mathbf{-5.1}$ & -- & $\mathbf{-7.0}$ \\
\bottomrule
\end{tabular*}

\caption{\textbf{The false note's damage depends on the setting.} Extra breaks
under the false note over \cond{fresh retries} of the same 200 correct attempts per setting (points,
attempt weights). Breaks include retries without an answer (\xref{Table}{tab:counting}). Bold:
the 95\% interval excludes zero; shading as in \xref{Table}{tab:false-note}; --: no separate final
response.}
\label{tab:false-note-setting}
\end{table}

\paragraph{Note wording.} \cond{Answer only~+~note} and \cond{final response~+~note} differ in what
the retry sees and in one word of the note (``That answer'' against ``That attempt''). To
separate the two, we swapped the notes: \cond{answer only~+~note} then takes the attempt note (\texttt{A previous attempt concluded
that the answer is \{A\}. That attempt was judged incorrect. Solve the problem.}) and \cond{final response~+~note}
the answer note (\texttt{That answer was judged incorrect.} before the instruction); everything else is
unchanged. We ran it on the four thinking settings after all other results were known. With either note,
about 15 points more correct attempts break with the \cond{answer only} than with the \cond{final response} (14.9
[11.9, 18.1] and 14.5 [11.1, 18.0]), and naming the answer rather than the attempt adds only about 2
points.

\paragraph{True and false notes.} Against the same text shown without the note, the note
makes retries that see the \cond{final response} leave a correct answer 15.2 points more often and
a wrong one 34.9 points more often, a ratio of 0.43 [0.34, 0.55]. With the \cond{answer only} the
ratio is 0.67 [0.56, 0.81], and without thinking 0.86; a ratio of 1 would mean that the
retry follows the note whether or not it is true.

\paragraph{Retries without an answer.} Breaks count retries that give no answer. \xref{Table}{tab:counting} counts
them three ways.

\begin{table}[t]
\centering\footnotesize\setlength{\tabcolsep}{2pt}
\begin{tabular*}{\columnwidth}{@{}l@{\extracolsep{\fill}}rrr@{}}
\toprule
 & \multicolumn{3}{c}{Retries without an answer} \\
\cmidrule(l){2-4}
 & as breaks & as missing & only moves$^{a}$ \\
\midrule
\textit{Thinking} & & & \\
\hspace{0.6em}Answer only + note & $+24.7$ & $+13.8$ & $+10.7$ \\
\hspace{0.6em}Final response + note & $+7.8$ & $+7.3$ & $+6.9$ \\
\hspace{0.6em}Gap between the two & 16.9 & 6.3$^{b}$ & 3.9 \\
\textit{Non-thinking} & & & \\
\hspace{0.6em}Answer only + note & $+20.9$ & $+14.7$ & $+13.3$ \\
\bottomrule
\end{tabular*}
\caption{\textbf{The false note's damage, counting retries without an answer three ways.} Extra breaks over a
\cond{fresh retry} under the false note (points). As breaks: as in \xref{Table}{tab:false-note}; as missing: left out;
$^{a}$only moves to another answer count as breaks. $^{b}$Paired on the 692 attempts where both conditions give an
answer.}
\label{tab:counting}
\end{table}

\paragraph{False-note sampling and reweighting.}\label{app:fn-sample} The false-note test uses the first 200 correct attempts of each setting's sampled attempts in selection
order, which takes attempts from the five difficulty levels in turn, so the sample does not
mirror all correct attempts: pooled with thinking it is harder, and \cond{fresh retries} break
9.9\% of it against 7.8\% of all correct attempts. Reweighting the sample within each setting
and level to the weights of all correct attempts raises the extra breaks of
\cond{answer only~+~note} from 24.7 to 30.2 points [25.5, 34.9] and those of the
\cond{final response~+~note} from 7.8 to 9.6 [6.0, 13.5]. The point below which the
\cond{final response~+~note} beats a \cond{fresh retry} then moves from $q = 0.50$ to 0.45
[0.38, 0.57] (holding its fix gain fixed), and a \cond{fresh retry}, \cond{answer only~+~note} and \cond{full attempt~+~note}
still trail \cond{note only} or the \cond{final response~+~note} on both rates (point estimates).

\section{Combining fixes and breaks \texorpdfstring{(\sref{sec:policy})}{}}
\label{app:policy}\label{app:accounting}

When at least three in four of the verifier's rejections are right, the final response and the note leave the most
retries correct (\xref{Section}{sec:policy}).

\paragraph{Assumptions.} Each condition's expected accuracy after one retry is
\xref{Equation}{eq:policy}, with its fix rate on all wrong attempts and its break rate under
the false note on the 200 correct attempts per setting (\xref{Appendix}{app:fn-sample}), both
with attempt weights and with intervals from the problem bootstrap. Here $q$ is the share of
the attempts judged incorrect that are in fact correct, not the verifier's error rate over all
attempts. The comparisons hold the measured conditional rates fixed; they assume one retry and
the attempts we selected, and they were not run in a deployed system, where the verifier's own
errors and later rounds would change them. \xref{Equation}{eq:policy} gives accuracy among the retried attempts; whole-pipeline
accuracy would also count the attempts accepted without retry.

\begin{figure}[t]
\centering
\includegraphics[width=\columnwidth]{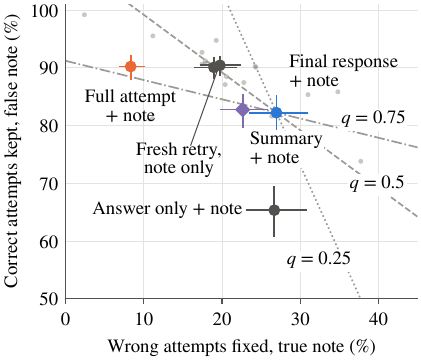}
\caption{\textbf{\cond{Answer only~+~note} and \cond{full attempt~+~note} are each worse than another condition on one
rate and no better on the other.} Reasoning models, pooled, with 95\% intervals; grey: single settings. Lines: the
same accuracy as the \cond{final response~+~note} when a share $q$ of the rejected attempts is in fact correct;
conditions above a line do better. Diamond: \cond{summary~+~note}, run after the other results were known.}
\label{fig:frontier}
\end{figure}

\paragraph{Crossovers with thinking.} For reasoning models, the \cond{final response~+~note} beats a
\cond{fresh retry} while $q < 0.50$ [0.36, 0.64], and beats the \cond{full attempt~+~note} while $q <
0.70$ [0.63, 0.77]. The \cond{final response~+~note} is never worse than \cond{answer only~+~note}, which fixes
as many wrong attempts but breaks 16.9 points more correct ones; it beats \cond{note only} while $q$ is
below about 0.47 (point estimates only). Above about $q = 0.5$, \cond{note only} and a
\cond{fresh retry} have the highest point estimates, within a point of each other; the
\cond{full attempt~+~note} beats a \cond{fresh retry} only when nearly every attempt judged
incorrect is in fact correct ($q > 0.99$, point estimate). These crossovers use the rates of the sample of \xref{Section}{sec:feedback-results}. On the rates of the attempts that real verifiers reject, the \cond{full attempt~+~note} catches up with the \cond{final response~+~note} at $q$ between 0.38 and 0.58, and with a \cond{fresh retry} between 0.36 and 0.53 (\xref{Appendix}{app:verifiers}).

\paragraph{Crossovers without thinking.} In the pool without thinking, \cond{answer only~+~note} beats a \cond{fresh retry}
while $q < 0.28$ [0.20, 0.37], and the \cond{full attempt~+~note} beats it only when $q > 0.31$
[0.05, 0.56]; \cond{note only}, \cond{answer only~+~note} and the \cond{full attempt~+~note} are the
conditions not beaten on both rates.

\begin{table}[t]
\centering\footnotesize
\setlength{\tabcolsep}{1.5pt}
\begin{tabular*}{\columnwidth}{@{}l@{\extracolsep{\fill}}rlr@{}}
\toprule
 & Fixed & 95\% & Output \\
Retry rule & (\%) & interval & tokens \\
\midrule
\multicolumn{4}{@{}l}{\textit{Fresh retry}} \\
\hspace{0.6em}one retry & 19.0 & {\scriptsize[16.3, 21.7]} & 19.7K \\
\hspace{0.6em}a second if the first repeats & 22.8 & {\scriptsize[19.6, 26.2]} & 26.6K \\
\hspace{0.6em}a second if the first is wrong$^\ast$ & 27.1 & {\scriptsize[23.4, 31.0]} & 35.6K \\
\multicolumn{4}{@{}l}{\textit{Final response + note}} \\
\hspace{0.6em}one retry & 27.0 & {\scriptsize[23.4, 30.6]} & 21.2K \\
\hspace{0.6em}a second if the first is wrong$^\ast$ & 36.3 & {\scriptsize[31.7, 41.1]} & 37.4K \\
\bottomrule
\end{tabular*}

\caption{\textbf{One retry with the \cond{final response~+~note} fixes about as many wrong attempts as
two \cond{fresh retries} behind a perfect verifier, for 60\% of the output tokens.} Wrong attempts
of the thinking settings (977; attempt weights). Repeats: a second retry when the first gives the
answer judged incorrect again (no verifier needed); $^\ast$: a second retry when the first is wrong
(perfect verifier). Output tokens: those of the retries a rule uses, averaged over attempts.}
\label{tab:retry-rules}
\end{table}

\paragraph{Retry rules.}\label{app:retry-rules} Each wrong attempt has two retries per condition, generated
independently from the same prompt. A rule with a second retry uses the attempt's other
stored retry, which does not see the first; both orders of the two retries are averaged.
\xref{Table}{tab:retry-rules} evaluates three rules this way on the 977 wrong attempts of the
thinking settings, with attempt weights and problem-bootstrap intervals; output tokens are
those of the retries a rule uses, so a second retry adds its tokens only when it is drawn. One retry with the \cond{final response~+~note} fixes 27.0\% of wrong attempts, about as many as a \cond{fresh retry} followed by a second when a perfect verifier rejects the first (27.1\%), with 21.2K output tokens on average against 35.6K.

\paragraph{Output caps.} Smaller output caps are applied after generation, which is exact because decoding does
not depend on the cap (a retry that finished within a smaller cap is unchanged by it): with thinking on and attempt weights, a \cond{fresh retry} breaks 86.9\%, 69.7\% and 37.1\% of
correct attempts at caps of 4K, 8K and 16K tokens, and a retry shown the \cond{full attempt}
21.6\%, 3.6\% and 1.2\%. We added the following comparison after the other results were known. With the note and at $q = 0.25$, the lead of the
\cond{final response} over the \cond{full attempt} falls from 12.0 points [9.8, 14.4] with our caps to 7.0 [4.9, 9.3] at 32K,
and at 16K the \cond{full attempt} leads by 3.9 [1.7, 5.9]. At 16K, though, many first attempts would not have finished either.
On those that would, the \cond{final response} still leads, by 4.4 points [1.2, 8.4]; at 8K and 4K too few such attempts
remain to tell (173 and 78 wrong ones). Token counts are output tokens per retry of a wrong attempt,
averaged with attempt weights unless marked unweighted; they measure output length, not
runtime or cost.

\begin{table*}[t]
\centering\footnotesize
\setlength{\tabcolsep}{3pt}
\begin{tabular*}{\textwidth}{@{}l@{\extracolsep{\fill}}rrrrrrr@{}}
\toprule
 & & & Final & Full & & & \\
 & & Fresh & response & attempt & Final response & Final response & Full attempt \\
Verifier & $q$ & retry & + note & + note & $-$ full attempt & $-$ fresh retry & catches up at $q =$ \\
\midrule
Vote, same setting & 0.16 & 29.0 & 29.8 & 17.4 & 12.5 \phantom{0}[9.5, 15.7] & $+0.8$ [$-2.4$, $+3.8$] & 0.38 [0.33, 0.44] \\
Vote, other three settings & 0.17 & 28.5 & 31.4 & 17.9 & 13.5 [10.5, 16.7] & $+2.9$ [$-0.9$, $+6.7$] & 0.50 [0.41, 0.61] \\
gpt-oss-120b as judge & 0.32 & 44.5 & 46.4 & 32.3 & 14.1 [10.6, 17.7] & $+1.9$ [$-1.3$, $+5.2$] & 0.58 [0.51, 0.66] \\
\bottomrule
\end{tabular*}
\caption{\textbf{Under three real verifiers, showing the reasoning costs 12.5 to 14.1 points; the final response
is not detectably better than a fresh retry.} Accuracy on each verifier's rejected set (\%), four thinking settings,
attempt weights, 95\% intervals; $q$: share of the rejected attempts that are correct. Last column: the share at which the
\cond{full attempt~+~note} would leave as many retries correct as the \cond{final response~+~note}.}
\label{tab:verifiers}
\end{table*}

\paragraph{Summaries.} For long-running agents, the Gemma-4 prompt guide recommends
feeding the model a plain-text summary of its earlier thoughts \citep{gemma2026prompt}. A summary that the model writes of its own attempt fixes more wrong
attempts than the \cond{full attempt} (8.3\% against 1.7\% on the 930 wrong attempts with a
summary; thinking, both without the note) but fewer than the \cond{final response} (11.3\%).
Writing it takes an extra call of 1.1K--2.1K output tokens per attempt on average
(unweighted, by setting), which the comparisons here do not count. The 200-word limit is an instruction and is not enforced. Truncated summaries
are dropped, and their attempts get no \cond{summary} retry (90 of the 5,126 attempts, 49 of them from
Olmo-3-7B-Think). Among the summaries of wrong attempts, 5\% contain the correct answer (checked in math and
puzzles only). Leaving those attempts out changes the fix difference between the \cond{summary} and the \cond{full attempt}
from $+6.6$ to $+6.7$ points with thinking and from $+1.3$ to $+1.1$ without. We ran the \cond{summary} with the
note after all other results were known, on the four thinking settings: on the 930 wrong attempts with a summary it fixes 22.6\%, 14.3 points [11.6, 17.2] more than without the note, 4.0 [0.8, 7.2] fewer than the \cond{final response~+~note} (26.6\% on these attempts) and 14.2 [11.7, 17.0] more than the \cond{full attempt~+~note}. On 778 correct attempts the false note makes it break 17.2\%, as often as the \cond{final response~+~note} (17.8\%; difference $-0.6$ [$-2.7$, $+1.5$]) and 17.2 points fewer than \cond{answer only~+~note}. At $q = 0.25$ it leaves 37.7\% of retries correct, and 52.7\% at $q = 0.5$; it overtakes the \cond{final response~+~note} only when
$q > 0.87$ (point estimates on the same attempts).

\section{Real verifiers, more retries and feedback \texorpdfstring{(\sref{sec:policy})}{}}
\label{app:verifiers}

Showing the reasoning costs 12 to 28 points in three separate checks: under real verifiers, in chains of up to three retries, and with feedback that names the violated clues (\xref{Section}{sec:policy}). All three were run after the other results were known.

\paragraph{Verifiers.} Each verifier judges the sampled attempts of the four thinking settings, and the
attempts it rejects are scored with the stored retries: a rejected wrong attempt counts as fixed if its retry is correct,
and a rejected correct attempt as kept if its retry under the false note stays correct. The first verifier rejects an
attempt whose answer is not the strict plurality answer of the setting's seven other first attempts at the problem; the
second uses the first attempts of the other three settings instead. The third is gpt-oss-120b (reasoning effort high, at
most 16,384 output tokens), shown the problem and the attempt's final response, but neither its reasoning nor the
reference answer; a reply without a verdict
counts as a rejection, as set before the run. Nearly a quarter of its replies (23\%) had none, almost all because they ran out
of tokens; leaving them out gives $q = 0.11$ and a gap of 28.7 points [23.5, 33.9] between the \cond{final response~+~note} and the \cond{full attempt~+~note}.
\xref{Table}{tab:verifiers} gives the accuracy on each rejected set.

\begin{table}[t]
\centering\footnotesize
\begin{tabular*}{\columnwidth}{@{}l@{\extracolsep{\fill}}rr@{}}
\toprule
Subset & Without & With \\
\midrule
Difficulty level 1 (hardest) & 20.7 & 21.9 \\
Difficulty level 2 & 32.3 & 24.7 \\
Difficulty level 3 & 49.9 & 30.4 \\
Difficulty level 4 & 66.7 & 35.5 \\
Difficulty level 5 (easiest) & 81.8 & 43.8 \\
Math & 35.1 & 26.7 \\
Multiple choice & 39.4 & 28.0 \\
Puzzles & 48.7 & 30.4 \\
\bottomrule
\end{tabular*}
\caption{\textbf{Leaving out the reasoning is better in every subset but the hardest level.} Retries correct
(\%) when one in four rejected attempts is correct (\xref{Equation}{eq:policy}), reasoning models; without the reasoning: \cond{final
response~+~note}; with it: \cond{full attempt~+~note}.}
\label{tab:strata}
\end{table}

\paragraph{Rates on the rejected set.} The rates of \xref{Equation}{eq:policy} shift with the verifier.
Correct attempts that a real verifier rejects are harder to keep: with the \cond{final response~+~note}, 37.5\% and
49.9\% are kept under the two votes, against 82.2\% in the sample of \xref{Section}{sec:feedback-results}; with the \cond{full attempt~+~note}, 71.9\% and
70.3\%, against 90.2\%. A
\cond{fresh retry} fixes more of the rejected wrong attempts (28.0\% and 23.2\%, against 19.0\%), while the fix rates
with the \cond{final response~+~note} (28.4\% and 27.6\%; 27.0\% in the sample) and with the \cond{full attempt~+~note}
(7.2\% and 7.2\%; 8.3\%) barely move. So on these sets the \cond{full attempt~+~note} would catch up with the \cond{final response~+~note} at a smaller share of
correct attempts than the 0.70 of the sample, but still above each verifier's own $q$ (\xref{Table}{tab:verifiers}). The same holds
against a \cond{fresh retry}: 0.36 [0.30, 0.43], 0.51 [0.37, 0.79] and 0.53 [0.46, 0.62], against 0.99. A verifier also changes the mix of tasks and difficulty among the rejected
attempts, so \xref{Table}{tab:strata} gives \xref{Equation}{eq:policy} within each difficulty level and task family.
Leaving out the reasoning is better in every subset except the hardest level, where few attempts can be fixed and the
\cond{full attempt} keeps more correct answers under a false note.

\paragraph{More retries.} A chain starts from a wrong attempt and stops at its first correct retry, as behind
a verifier that knows the reference answer. The first retry is the stored one; the second and third are new, and each is
shown either the latest attempt or every earlier attempt, each followed by the note. After three retries, the
\cond{final response~+~note} of the latest attempt has fixed 39.6\% of wrong attempts and the \cond{full attempt~+~note}
20.0\% ($-19.6$ points [$-23.8$, $-15.4$]); with every earlier attempt shown, the final responses alone fix 41.1\% and
the full attempts 12.9\% ($-28.2$ [$-32.7$, $-23.9$]). The comparisons use the 890 of the 977 attempts (889 with every
earlier final response) for which every retry could be shown to the next one. The others, about two thirds of them from
Qwen3.5-9B, have a retry whose text contains a tag that the prompt or the chat template uses.

\paragraph{Feedback that names the violated clues.} On the 129 wrong puzzle attempts whose answer violates
a statement or clue that can be checked (of 135), Z3 lists the violated ones, and the list follows the note. The
\cond{final response} then fixes 27.7\% and the \cond{full attempt} 8.4\% ($-19.2$ points [$-26.6$, $-13.5$]), against
$-25.9$ [$-34.1$, $-18.6$] with the note alone on the same attempts. The feedback helps neither condition detectably
($-6.1$ [$-14.1$, $+0.9$] with the final response, $+0.6$ [$-2.2$, $+3.8$] with the full attempt). Olmo-3-7B-Think made
57\% of these attempts. Only puzzles allow this check, since their violated clues can be found automatically.

\end{document}